\documentclass[letterpaper]{article} 
\usepackage{aaai2027}  
\usepackage[hyphens]{url}  
\usepackage{graphicx} 
\usepackage{natbib}  
\usepackage{caption} 
\usepackage{amsmath,amsthm,amsfonts,amssymb,mathtools}
\usepackage{booktabs}
\usepackage{algorithm}
\usepackage{algorithmic}
\usepackage{tikz}
\usetikzlibrary{arrows.meta,backgrounds,shapes.geometric,decorations.pathreplacing}

\newcommand{\A}{\mathbf A}
\newcommand{\D}{\mathbf D}
\newcommand{\I}{\mathbf I}
\newcommand{\vx}{\mathbf x}
\newcommand{\SR}{\mathsf{SR}}
\newcommand{\DA}{\mathsf{DA}}
\newcommand{\multiset}[1]{\bigl\{\!\!\bigl\{#1\bigr\}\!\!\bigr\}}
\newcommand{\HASH}{\operatorname{HASH}}
\newcommand{\MLP}{\operatorname{MLP}}

\newtheorem{theorem}{Theorem}
\newtheorem{lemma}[theorem]{Lemma}
\newtheorem{proposition}[theorem]{Proposition}

\title{Decomposition-Adaptive 2-FWL:\\
Efficient Graph Representation Learning via Cut Vertices and Separation Pairs}

\author{
    Rongqin Chen\textsuperscript{\rm 1},
    Lei Lu\textsuperscript{\rm 1},
    Xuanyi Pan\textsuperscript{\rm 1},
    Fan Mo\textsuperscript{\rm 2,\rm 3},
    Yan Li\textsuperscript{\rm 4},
    Pak Lon Ip\textsuperscript{\rm 1},
    Dan Wu\textsuperscript{\rm 5},
    Leong Hou U\textsuperscript{\rm 1}\corresponding
}
\affiliations{
    \textsuperscript{\rm 1}University of Macau\quad
    \textsuperscript{\rm 2}ZOZO Research\quad
    \textsuperscript{\rm 3}Waseda University\\
    \textsuperscript{\rm 4}Shenzhen Polytechnic University\quad
    \textsuperscript{\rm 5}Shenzhen Institutes of Advanced Technology, Chinese Academy of Sciences\\
    {\small Rongqin Chen (chen.rongqin@connect.um.edu.mo), Lei Lu (yc57430@um.edu.mo), Xuanyi Pan (mc56550@um.edu.mo),\\
    Fan Mo (bakubonn@toki.waseda.jp), Yan Li (yb57411@um.edu.mo), Pak Lon Ip (paklonip@um.edu.mo),\\
    Dan Wu (dan.wu@siat.ac.cn), Leong Hou U (ryanlhu@um.edu.mo)}
}

\nocopyright
\begin{document}

\maketitle

\begin{abstract}
  Higher-order graph neural networks based on 2-dimensional Folklore
  Weisfeiler--Leman refinement (2-FWL) match 3-WL in graph-distinguishing power
  and exceed standard message-passing networks, but evaluate \(\Theta(n^3)\)
  pair--pivot interactions per round. Prior block--cut sparsification
  (Co-Sparsify) exploits one-vertex cut vertices yet leaves every biconnected
  block dense. We introduce \textbf{Decomposition-Adaptive 2-FWL}
  (\textbf{DA-2-FWL}), a canonical sparsification that extends structural
  boundaries to two-vertex separation pairs via the SPQR decomposition. It
  retains complete pair--pivot domains inside each cycle-like or triconnected
  piece, communicates across pieces through ordinary pair states indexed by
  shared separator vertices, and uses original edges for global connectivity.
  With \(n\) vertices, \(m\) edges, and largest piece \(s_{\max}\), one round
  uses \(O(\min\{n^2,s_{\max}(n+m)+m+n\})\) pairs and
  \(O(\min\{n^3,s_{\max}^{2}(n+m)+m+n\})\) triples (cubic on long cycles or
  large triconnected pieces). We prove isomorphism invariance, within-piece
  completeness, global reachability, expressivity strictly beyond 1-WL, and
  Dense-2-FWL equivalence on R-free (including treewidth-\(\leq 2\)) graphs.
  Across evaluated benchmarks, stable DA-2-FWL matches Dense-2-FWL's binary
  decisions on smaller domains, and DA-PPGN cuts interactions, peak GPU memory,
  and dataset-dependent epoch time over CoSp-PPGN with comparable fidelity.
\end{abstract}

\begin{links}
  \link{Code}{https://github.com/RongqinChen/DA-2-FWL}
\end{links}

\section{Introduction}\label{sec:introduction}

Higher-order graph neural networks (GNNs) overcome a well-known expressivity
limit of standard message-passing networks (MPNNs), whose graph-distinguishing
power is bounded by the 1-dimensional Weisfeiler--Leman test
(1-WL)~\cite{xu2018powerful,morris2018weisfeiler}. By representing ordered
vertex pairs \((u,v)\) and aggregating over every pivot vertex \(t\) through
child pairs \((u,t)\) and \((t,v)\), 2-dimensional Folklore WL (2-FWL) matches
3-WL in graph-distinguishing power~\cite{maron2019provably}. Neural
realizations such as PPGN~\cite{maron2019provably} and
CoSp-PPGN~\cite{chen2026connectivityguided} achieve strong results on
molecular regression and graph classification, but dense pair--pivot refinement
requires \(\Theta(n^2)\) pair states and \(\Theta(n^3)\) interactions per
round, limiting scalability.

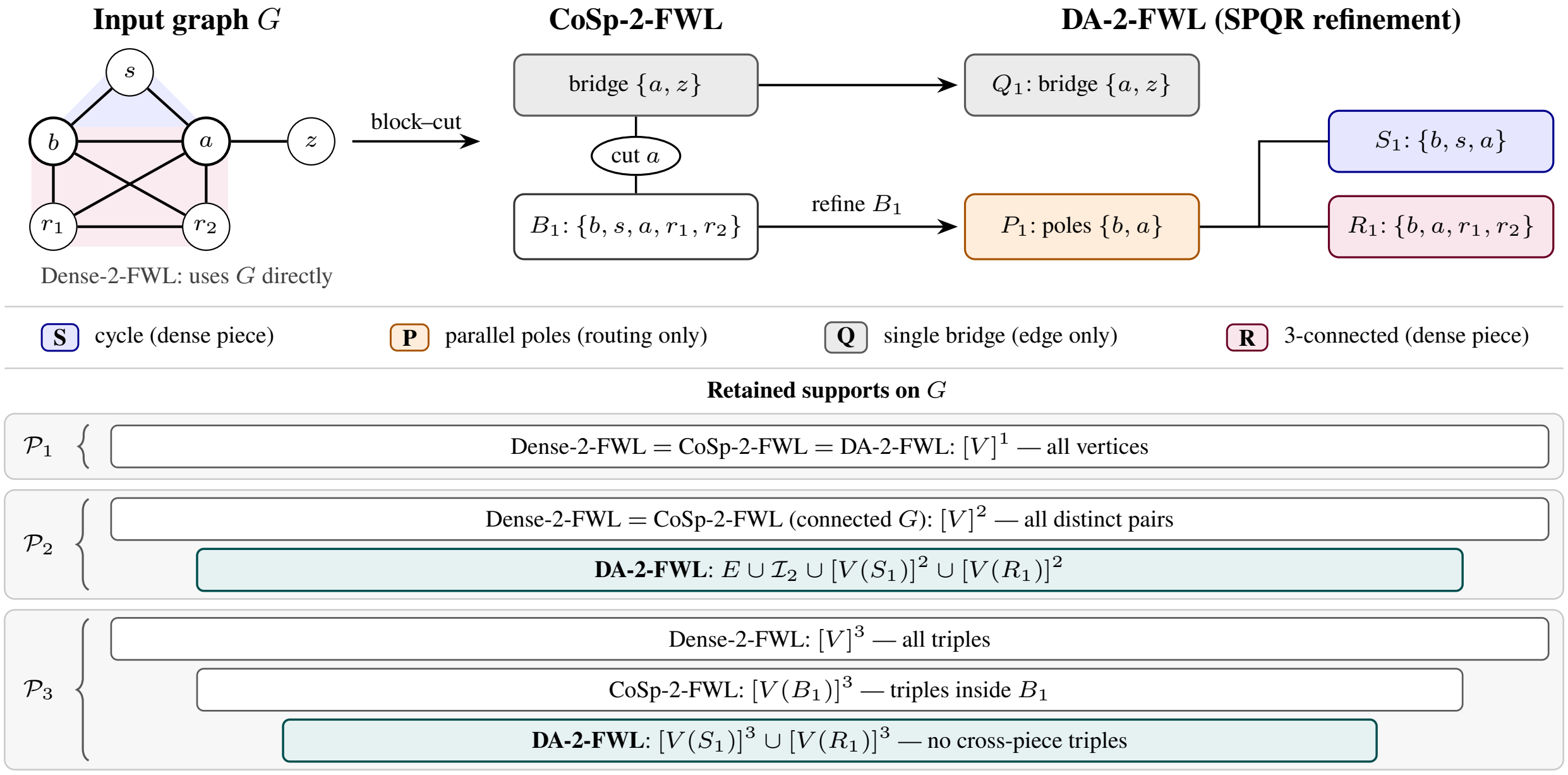
\begin{figure*}[t]
  \centering
  \begin{tikzpicture}[
    x=1cm, y=0.95cm,
    >=Stealth,
    vnode/.style={circle, draw=black, fill=white, minimum size=14pt, inner sep=0pt, font=\scriptsize},
    sepnode/.style={circle, draw=black, thick, fill=white, minimum size=14pt, inner sep=0pt, font=\scriptsize},
    box/.style={rectangle, rounded corners=3pt, draw=black!80, line width=0.6pt, align=center, font=\scriptsize, inner sep=3.5pt},
    sbox/.style={box, fill=blue!10, draw=blue!55!black},
    pbox/.style={box, fill=orange!14, draw=orange!65!black},
    qbox/.style={box, fill=black!8, draw=black!65},
    rbox/.style={box, fill=purple!10, draw=purple!55!black},
    bar/.style={rectangle, rounded corners=2pt, draw=black!65, line width=0.5pt, fill=white, minimum height=12.5pt, inner sep=2pt, font=\scriptsize},
    dabar/.style={bar, fill=teal!10, draw=teal!60!black, line width=0.65pt},
    pill/.style={rectangle, rounded corners=2pt, line width=0.55pt, inner xsep=3.5pt, inner ysep=1.5pt, font=\scriptsize\bfseries},
    grpbox/.style={rounded corners=3pt, fill=black!3, draw=black!22, line width=0.45pt}
  ]
    \node[font=\footnotesize\bfseries] at (2.05, 7.90) {Input graph \(G\)};
    \node[font=\footnotesize\bfseries] at (6.75, 7.90) {CoSp-2-FWL};
    \node[font=\footnotesize\bfseries] at (13.30, 7.90) {DA-2-FWL (SPQR refinement)};

    \node[vnode]   (s)  at (1.45, 7.34) {\(s\)};
    \node[sepnode] (b)  at (0.65, 6.58) {\(b\)};
    \node[sepnode] (a)  at (2.25, 6.58) {\(a\)};
    \node[vnode]   (z)  at (3.35, 6.58) {\(z\)};
    \node[vnode]   (r1) at (0.65, 5.64) {\(r_1\)};
    \node[vnode]   (r2) at (2.25, 5.64) {\(r_2\)};
    \begin{scope}[on background layer]
      \fill[blue!8, rounded corners=4pt] (0.42, 6.48) -- (1.45, 7.58) -- (2.48, 6.48) -- cycle;
      \fill[purple!8, rounded corners=4pt] (0.42, 5.42) rectangle (2.48, 6.74);
    \end{scope}
    \draw[line width=0.8pt] (b)--(s)--(a)--(b) (b)--(r1)--(r2)--(a) (b)--(r2) (a)--(r1) (a)--(z);
    \node[font=\scriptsize, text=black!75, inner sep=1.5pt] at (2.05, 5.08) {Dense-2-FWL: uses \(G\) directly};

    \draw[->, line width=0.7pt] (3.78, 6.58) -- node[above, font=\scriptsize] {block--cut} (5.12, 6.58);

    \node[qbox, minimum width=2.55cm, minimum height=0.64cm] (bcQ) at (6.75, 7.20) {bridge \(\{a,z\}\)};
    \node[ellipse, draw=black, fill=white, line width=0.6pt, font=\scriptsize, inner sep=2pt] (bcA) at (6.75, 6.42) {cut \(a\)};
    \node[box, fill=white, minimum width=2.55cm, minimum height=0.68cm] (bcB) at (6.75, 5.64) {\(B_1\): \(\{b,s,a,r_1,r_2\}\)};
    \draw[line width=0.65pt] (bcQ)--(bcA)--(bcB);

    \draw[->, line width=0.7pt] (bcQ.east) -- (10.12, 7.20);
    \draw[->, line width=0.7pt] (bcB.east) -- node[above, font=\scriptsize] {refine \(B_1\)} (10.12, 5.64);

    \node[qbox, minimum width=2.45cm, minimum height=0.64cm] (spQ) at (11.42, 7.20) {\(Q_1\): bridge \(\{a,z\}\)};
    \node[pbox, minimum width=2.45cm, minimum height=0.68cm] (spP) at (11.42, 5.64) {\(P_1\): poles \(\{b,a\}\)};
    \node[sbox, minimum width=2.35cm, minimum height=0.64cm] (spS) at (15.18, 6.58) {\(S_1\): \(\{b,s,a\}\)};
    \node[rbox, minimum width=2.35cm, minimum height=0.64cm] (spR) at (15.18, 5.64) {\(R_1\): \(\{b,a,r_1,r_2\}\)};
    \draw[line width=0.65pt] (spP.east) -- ++(0.62,0) |- (spS.west);
    \draw[line width=0.65pt] (spP.east) -- (spR.west);

    \draw[black!18, line width=0.5pt] (0.14, 4.76) -- (16.46, 4.76);
    \node[pill, fill=blue!10, draw=blue!55!black] (lgS) at (0.72, 4.42) {S};
    \node[anchor=west, xshift=3.5pt, font=\scriptsize, inner sep=1pt] at (lgS.east) {cycle (dense piece)};
    \node[pill, fill=orange!14, draw=orange!65!black] (lgP) at (4.38, 4.42) {P};
    \node[anchor=west, xshift=3.5pt, font=\scriptsize, inner sep=1pt] at (lgP.east) {parallel poles (routing only)};
    \node[pill, fill=black!8, draw=black!65] (lgQ) at (8.95, 4.42) {Q};
    \node[anchor=west, xshift=3.5pt, font=\scriptsize, inner sep=1pt] at (lgQ.east) {single bridge (edge only)};
    \node[pill, fill=purple!10, draw=purple!55!black] (lgR) at (13.15, 4.42) {R};
    \node[anchor=west, xshift=3.5pt, font=\scriptsize, inner sep=1pt] at (lgR.east) {3-connected (dense piece)};
    \draw[black!18, line width=0.5pt] (0.14, 4.08) -- (16.46, 4.08);

    \node[font=\scriptsize\bfseries, inner sep=1.5pt] at (8.75, 3.82) {Retained supports on \(G\)};

    \begin{scope}[on background layer]
      \draw[grpbox] (0.14, 2.86) rectangle (16.46, 3.58);
      \draw[grpbox] (0.14, 1.54) rectangle (16.46, 2.74);
      \draw[grpbox] (0.14, -0.34) rectangle (16.46, 1.42);
    \end{scope}

    \node[font=\scriptsize\bfseries] at (0.50, 3.22) {\(\mathcal{P}_1\)};
    \draw[decorate, decoration={brace, amplitude=3pt}, black!65, line width=0.6pt] (1.02, 2.98) -- (1.02, 3.46);
    \node[bar, minimum width=15.05cm] at (8.78, 3.22) {Dense-2-FWL \(=\) CoSp-2-FWL \(=\) DA-2-FWL: \([V]^1\) --- all vertices};

    \node[font=\scriptsize\bfseries] at (0.50, 2.14) {\(\mathcal{P}_2\)};
    \draw[decorate, decoration={brace, amplitude=3.5pt}, black!65, line width=0.6pt] (1.02, 1.64) -- (1.02, 2.64);
    \node[bar, minimum width=15.05cm]   at (8.78, 2.42) {Dense-2-FWL \(=\) CoSp-2-FWL (connected \(G\)): \([V]^2\) --- all distinct pairs};
    \node[dabar, minimum width=13.25cm] at (8.78, 1.86) {\textbf{DA-2-FWL}: \(E\cup\mathcal{I}_2\cup[V(S_1)]^2\cup[V(R_1)]^2\)};

    \node[font=\scriptsize\bfseries] at (0.50, 0.54) {\(\mathcal{P}_3\)};
    \draw[decorate, decoration={brace, amplitude=3.5pt}, black!65, line width=0.6pt] (1.02, -0.24) -- (1.02, 1.32);
    \node[bar, minimum width=15.05cm]   at (8.78, 1.10) {Dense-2-FWL: \([V]^3\) --- all triples};
    \node[bar, minimum width=13.25cm]   at (8.78, 0.54) {CoSp-2-FWL: \([V(B_1)]^3\) --- triples inside \(B_1\)};
    \node[dabar, minimum width=11.45cm] at (8.78, -0.02) {\textbf{DA-2-FWL}: \([V(S_1)]^3\cup[V(R_1)]^3\) --- no cross-piece triples};
  \end{tikzpicture}
  \caption{Dense-2-FWL, CoSp-2-FWL, and DA-2-FWL domains on one graph. SPQR
    splits block \(B_1\) into a cycle-like serial S-piece \(S_1\) and
    triconnected R-piece \(R_1\), keeping internal and native-edge triples
    while sharing separator pair states across pieces.}
  \label{fig:decomposition_and_retained_domains}
\end{figure*}

Co-Sparsify~\cite{chen2026connectivityguided} reduces this cost using the
block--cut decomposition. Within each connected component, it keeps all ordered
pair states and repeated-vertex interactions, while restricting distinct-vertex
interactions to vertices in the same biconnected block. This preserves full
2-FWL expressivity, but stops at one-vertex cut vertices: a biconnected block
remains dense even when removing two vertices splits it into much smaller
parts.

We extend structural sparsification from cut vertices to two-vertex
\emph{separation pairs}. DA-2-FWL first applies the block--cut decomposition,
then runs the canonical SPQR decomposition inside each non-bridge block. It
retains every pair--pivot triple whose vertices lie in one cycle-like S-piece
or triconnected R-piece, and lets pieces communicate through ordinary pair
states indexed by their shared separator vertices. Storage and computation
therefore adapt to piece size rather than block size, letting canonical graph
structure determine where dense higher-order reasoning is spent.

Figure~\ref{fig:decomposition_and_retained_domains} illustrates this design.
Pieces meeting at cut vertex \(a\) share the self-pair \((a,a)\), while pieces
meeting at separation pair \(\{a,b\}\) share \((a,b)\) and \((b,a)\) without
auxiliary router nodes. Original-edge interactions connect these shared states
within each connected component, though information may take more rounds to
cross multiple pieces. The retained domain ranges from edge-supported updates
on trees to dense 2-FWL on triconnected graphs, so a long cycle or large
R-piece remains a cubic worst case.

Throughout, we separate theoretical expressivity guarantees, algebraic
interaction-count savings, and measured system efficiency, since realized
wall-clock speedups depend on graph structure and fixed per-batch overhead.

Our contributions are:
\begin{itemize}
  \item We introduce DA-2-FWL, a canonical structural sparsification that
        extends connectivity-guided 2-FWL from cut vertices to separation pairs
        via SPQR decomposition without non-canonical choices.
  \item We characterize the retained domain and prove piece-adaptive
        complexity, within-piece domain completeness, componentwise
        reachability with a latency bound, expressive power strictly beyond
        1-WL, and stable Dense-2-FWL equivalence on R-free (including
        treewidth-\(\leq 2\)) graphs.
  \item We instantiate DA-PPGN and show in matched evaluations that SPQR-level
        sparsification removes interactions unavailable to CoSp-PPGN, lowering
        workload, peak allocated GPU memory, and dataset-dependent mean epoch
        time with comparable predictive fidelity.
\end{itemize}

\section{Preliminaries}\label{sec:preliminaries}

Let \(G=(V,E)\) be a finite, simple, undirected graph, with \(n=|V|\),
\(m=|E|\), adjacency matrix \(\A\), and identity matrix \(\I\). We write
\(N_G(v)\) for the neighbors of \(v\), and \(\lambda_v\) for the input label
of \(v\); on an unlabeled graph, every \(\lambda_v\) is the same. A
\emph{color} is an abstract discrete state. The map \(\HASH\) is injective and
shared across graphs, so equal inputs always receive equal colors. Graph
comparisons use joint canonical recoloring; the idealized analysis therefore
has no numerical hash collisions.

\subsection{From 1-WL to Pair--Pivot Refinement}
\label{sec:dense_pair_triple}

1-WL starts from \(c_v^{(0)}=\HASH(\lambda_v)\) and updates
\(c_v^{(\ell+1)}=\HASH(c_v^{(\ell)}, \multiset{c_u^{(\ell)}\mid u\in N_G(v)})\);
two graphs are \emph{distinguished} when their stable color multisets differ.
Dense-2-FWL lifts this to all ordered pairs \((u,v)\) with
\(C^{(0)}_{u,v}=\HASH(\I_{u,v},\A_{u,v},\lambda_u,\lambda_v)\) and
\[
  C^{(\ell+1)}_{u,v}=\HASH\!\Bigl(
  C^{(\ell)}_{u,v},\;
  \multiset{(C^{(\ell)}_{u,t},C^{(\ell)}_{t,v}) \mid t\in V(G)}
  \Bigr).
\]
Here pivot \(t\) sends \((C_{u,t}^{(\ell)},C_{t,v}^{(\ell)})\) from two
\emph{child pairs} to target \((u,v)\); we call \((u,t,v)\) a
\emph{pair--pivot triple}. Dense-2-FWL stores \(n^2\) pair states and evaluates
\(n^3\) triples per round.

\subsection{Graph Decompositions}\label{sec:graph_decomposition}

A \emph{vertex separator} is a set of vertices whose removal increases the
number of connected components. A size-one separator is a \emph{cut vertex},
and a \emph{bridge} is an edge whose removal disconnects its component. A
\emph{biconnected component} is a maximal subgraph with at least three vertices
and no cut vertex. The \emph{block--cut tree} links each block---a bridge, a
biconnected component, or an isolated-vertex singleton---to the cut vertices
it contains. Distinct non-singleton blocks share at most one cut vertex, so
each connected component yields a tree.

Within a non-bridge block, an \emph{SPQR tree} exposes \emph{separation
pairs}: vertex pairs whose removal disconnects the block. Each SPQR node has a
skeleton on original graph vertices:
\begin{itemize}
  \item an S-skeleton is a cycle (serial composition);
  \item a P-skeleton records at least three parallel connections between the
        same two vertices;
  \item an R-skeleton is a 3-connected core;
  \item a Q-skeleton represents one edge.
\end{itemize}
We call an input-graph edge a \emph{native edge}; its copy in an SPQR skeleton
is a \emph{real edge}. A \emph{virtual edge} marks an attachment to a
neighboring skeleton, and matched virtual edges share two endpoints called
\emph{poles} that form a two-vertex interface. We use normalized SPQR trees
with maximal S- and P-skeletons; a bridge forms an isolated Q-skeleton, while
real edges inside a non-bridge block stay in their S/P/R skeleton.

Kiefer and Neuen show that stable 2-FWL pair colors (termed ``2-dimensional
WL'' in their notation) identify cut vertices and separation pairs and
determine the triconnected decomposition~\cite{kiefer2019power}. The
refinement does not output the decomposition; we compute the block--cut and
SPQR structures during preprocessing.

Both decompositions are canonical up to internal skeleton symmetries%
~\cite{hopcroft1973algorithm,dibattista1996spqr,gutwenger2001linear}.
Consequently, an isomorphism maps each selected piece, interface, and
interaction to its counterpart. The retained domain therefore does not depend
on vertex numbering.

\section{Decomposition-Adaptive 2-FWL}\label{sec:method}

DA-2-FWL retains all triples inside every maximal S- or R-skeleton plus all
repeated-vertex triples on native edges and exposed pole pairs, then projects
retained triples onto active pair states (Algorithm~\ref{alg:da2fwl}).

\subsection{Pieces and Shared Interfaces}\label{sec:pieces_interfaces}

Let \(\mathcal C_{\mathrm S}(G)\) and \(\mathcal C_{\mathrm R}(G)\) be the
sets of S- and R-skeletons over all blocks, and write
\[
  \mathcal C_{\SR}(G)
  =\mathcal C_{\mathrm S}(G)\cup\mathcal C_{\mathrm R}(G).
\]
Let \(\mathcal I_2(G)\) contain every unordered pole pair exposed by matched
virtual edges or by a P-skeleton. Keeping these pairs explicitly makes the
domain independent of whether an implementation creates real-edge Q-nodes.
We call the S- and R-skeletons \emph{retained pieces} and keep every triple
inside them. Independently, each native edge contributes only the triples
supported by its endpoints; a Q-skeleton adds no larger domain.

At a cut vertex \(c\), all incident blocks share the self-pair \((c,c)\); at
SPQR poles \(a,b\), incident skeletons share \((a,b)\) and \((b,a)\). A
P-skeleton contributes only the six repeated-vertex triples on its poles.
Virtual edges record incidence alone: they add no native edges, dedicated
features, or auxiliary router states, because dense 2-FWL already maintains a
canonical state for each separator pair.

An R-skeleton is internally 3-connected and admits no further SPQR split; for a
maximal S-skeleton cycle, choosing arbitrary diagonals breaks isomorphism
invariance, whereas symmetrizing over all diagonals restores the full cycle
domain. We therefore keep each S- and R-piece dense. Two-vertex
separators sit at a natural boundary for 2-FWL: pair states natively match
two-vertex interfaces, stable 2-FWL identifies separation pairs, and SPQR
decomposition is canonical in linear time. Larger \(k\)-vertex separators
(\(k\geq 3\)) do not map to single 2-FWL pair states and require separate
interface rules and expressivity analysis.

\subsection{From Supports to Retained Triples}

The \emph{support} of \((u,t,v)\) is the set \(\{u,t,v\}\) of distinct
vertices. For distinct \(u,t,v\), the triples \((u,u,u)\), \((u,v,u)\), and
\((u,t,v)\) have support sizes one, two, and three. Supports are only a way to
remove duplicates; they are not model states.

For a set \(X\), let \([X]^k\) be its \(k\)-element subsets. DA-2-FWL retains
the following supports:
\begin{equation}
  \begin{aligned}
    \mathcal P_1(G)
     & =\{\{v\}\mid v\in V\},                                  \\
    \mathcal P_2(G)
     & =E\cup\mathcal I_2(G)
       \cup\!\bigcup_{D\in\mathcal C_{\SR}(G)}[V(D)]^2,        \\
    \mathcal P_3(G)
     & =\bigcup_{D\in\mathcal C_{\SR}(G)}[V(D)]^3,             \\
    \mathcal P_{\DA}(G)
     & =\mathcal P_1(G)\cup\mathcal P_2(G)\cup\mathcal P_3(G).
  \end{aligned}
  \label{eq:retained_supports}
\end{equation}
Thus every vertex, native edge, and exposed pole pair is retained, together
with every pair and triple contained in an S/R-piece.

An ordered triple is retained exactly when its support is retained:
\begin{equation}
  \mathcal T_{\DA}(G)
  =\{(u,t,v)\in V^3\mid \{u,t,v\}\in\mathcal P_{\DA}(G)\}.
  \label{eq:retained_triples}
\end{equation}
A singleton \(\{u\}\) yields \((u,u,u)\); a two-vertex support \(\{a,b\}\)
yields the six \emph{degenerate} triples
\((a,a,b),(a,b,a),(a,b,b),(b,a,a),(b,a,b),(b,b,a)\); and a three-vertex support
yields its six \emph{non-degenerate} permutations. These degenerate triples let
edge pairs and endpoint self-pairs read each other, which enables exact 1-WL
simulation (Lemma~\ref{lem:da_dominates_one_wl}).
As boundary cases, a tree retains \(n+6m\) triples, whereas a single cycle or
triconnected graph recovers the full dense domain.

\subsection{Active Pairs, Refinement, and Readout}

The \emph{active-pair domain} is the projection of the retained triples onto
all target and child positions:
\[
  \mathcal A_{\DA}^{\mathrm{pair}}(G)
  =\bigcup_{(u,t,v)\in\mathcal T_{\DA}(G)}
  \{(u,v),(u,t),(t,v)\}.
\]
This is the smallest pair domain on which every retained update is defined.
For an active target \((u,v)\), the permitted pivots are
\[
  \mathcal N_{\DA}^{G}(u,v)
  =\{t\in V\mid(u,t,v)\in\mathcal T_{\DA}(G)\}.
\]

Initialization is identical to dense 2-FWL on the active domain:
\[
  \chi_{u,v}^{(0)}
  =\HASH(\I_{u,v},\A_{u,v},\lambda_u,\lambda_v).
\]
At round \(\ell+1\), target \((u,v)\) aggregates exactly its retained
pair--pivot messages:
\[
  \chi_{u,v}^{(\ell+1)}=\HASH\!\left(
  \chi_{u,v}^{(\ell)},
  \multiset{
      (\chi_{u,t}^{(\ell)},\chi_{t,v}^{(\ell)})
      \mid t\in\mathcal N_{\DA}^{G}(u,v)
    }
  \right).
\]
Keeping the previous color makes refinement monotone: color classes may split
but cannot merge. A finite graph therefore reaches a stable partition, whose
canonical colors are denoted by \(\chi^{(\infty)}\). The graph signature is
\[
  \eta_{\DA}(G)=\HASH_{\mathrm{graph}}\!\left(
  \multiset{
      \chi_{u,v}^{(\infty)}
      \mid (u,v)\in\mathcal A_{\DA}^{\mathrm{pair}}(G)
    }
  \right),
\]
where \(\HASH_{\mathrm{graph}}\) is injective on finite multisets.
Algorithm~\ref{alg:da2fwl} summarizes the full pipeline, and
Table~\ref{tab:method_comparison} contrasts Dense-2-FWL, CoSp-2-FWL, and
DA-2-FWL.

\begin{algorithm}[t]
  \caption{DA-2-FWL Domain Construction and Refinement}
  \label{alg:da2fwl}
  \begin{algorithmic}[1]
    \REQUIRE Graph \(G=(V,E)\) with vertex labels \(\lambda\)
    \STATE Compute block--cut tree and normalized SPQR trees of non-bridge blocks to obtain \(\mathcal C_{\SR}(G)\) and pole pairs \(\mathcal I_2(G)\).
    \STATE Form retained supports \(\mathcal P_1,\mathcal P_2,\mathcal P_3\) via~\eqref{eq:retained_supports}.
    \STATE Expand supports to ordered triples \(\mathcal T_{\DA}(G)\) via~\eqref{eq:retained_triples}.
    \STATE Project \(\mathcal T_{\DA}(G)\) onto active pairs \(\mathcal A_{\DA}^{\mathrm{pair}}(G)\) and pivot sets \(\mathcal N_{\DA}^G(u,v)\).
    \STATE Initialize \(\chi_{u,v}^{(0)}\) on \(\mathcal A_{\DA}^{\mathrm{pair}}(G)\) and iterate retained pair--pivot updates until stabilization; output \(\eta_{\DA}(G)\).
  \end{algorithmic}
\end{algorithm}

\begin{table}[t]
  \centering
  \footnotesize
  \setlength{\tabcolsep}{1.8pt}
  \begin{tabular}{@{}llll@{}}
    \toprule
    Method & Boundary & Triples/round & Expressivity \\
    \midrule
    Dense-2-FWL & None & \(\Theta(n^3)\) & Full 2-FWL \\
    CoSp-2-FWL & Cut vertices & Block-adapt. & Full 2-FWL \\
    DA-2-FWL & Cut + sep.\ pairs & Piece-adapt. & \({>}1\)-WL; \(\mathrm{tw}{\leq}2\) full \\
    \bottomrule
  \end{tabular}
  \caption{Conceptual comparison of Dense-2-FWL, CoSp-2-FWL, and DA-2-FWL.
    ``\(\mathrm{tw}\leq 2\) full'' denotes stable distinction equivalence to
    Dense-2-FWL when both graphs have treewidth at most 2
    (Proposition~\ref{prop:treewidth_two}).}
  \label{tab:method_comparison}
\end{table}

\begin{proposition}[Isomorphism invariance]
  \label{prop:isomorphism_invariance}
  Any label-preserving isomorphism \(\pi:G\to H\) maps active pairs and retained
  triples bijectively, gives \(\chi_{u,v}^{(\ell)}=\chi_{\pi(u),\pi(v)}^{(\ell)}\)
  for all \(\ell\), and preserves \(\eta_{\DA}(G)=\eta_{\DA}(H)\). (Proof in
  Appendix~A.1: canonical decompositions preserve~\eqref{eq:retained_supports}.)
\end{proposition}

\section{Theoretical Analysis}\label{sec:theory}

\subsection{Within-Piece Domain Completeness}\label{sec:local_fidelity}

\begin{proposition}[Complete within-piece pair--pivot domain]
  \label{prop:complete_local_domain}
  For every S- or R-piece \(D\), \(\mathcal T_{\DA}(G)\cap V(D)^3=V(D)^3\).
  (Follows directly from~\eqref{eq:retained_supports}--\eqref{eq:retained_triples}.)
\end{proposition}

Thus DA-2-FWL preserves every local 2-FWL interaction inside each cycle or
3-connected core, directly explaining lossless refinement on pure cycles and
triconnected graphs.

\subsection{Storage and Interaction Complexity}\label{sec:complexity}

Let \(s_{\max}=\max(\{|V(D)|:D\in\mathcal C_{\SR}(G)\}\cup\{0\})\).

\begin{proposition}[Decomposition-adaptive complexity]
  \label{prop:complexity}
  The active domain and retained triples satisfy
  \(|\mathcal A_{\DA}^{\mathrm{pair}}(G)|=n+2|\mathcal P_2(G)|\) and
  \(|\mathcal T_{\DA}(G)|=n+6|\mathcal P_2(G)|+6|\mathcal P_3(G)|\). Hence
  DA-2-FWL uses \(O(\min\{n^2,s_{\max}(n+m)+m+n\})\) pair states and
  \(O(\min\{n^3,s_{\max}^2(n+m)+m+n\})\) interactions per round (where the
  \(+m+n\) term covers graphs with \(s_{\max}=0\), such as trees).
\end{proposition}
\begin{proof}[Proof sketch]
  Counting supports of sizes 1, 2, and 3 yields the exact identities. Linear
  SPQR size \(\sum_{D\in\mathcal C_{\SR}(G)}|V(D)|=O(n+m)\)%
  ~\cite{gutwenger2001linear} with \(s_D^2\leq s_{\max}s_D\) and
  \(s_D^3\leq s_{\max}^2s_D\) gives the piece-adaptive bounds (full proof in
  Appendix~A.1).
\end{proof}

The bounds adapt to the exposed pieces; graph sparsity alone is not enough. A
long cycle or a large triconnected R-piece still incurs cubic work, although
separation pairs continue to eliminate cross-piece interactions even when one
piece is large. Conversely, when \(m=O(n)\) and \(s_{\max}=O(1)\),
Proposition~\ref{prop:complexity} yields linear pair storage and linear
interactions per round---even on biconnected graphs where CoSp-2-FWL remains
dense. Because block--cut and normalized SPQR trees can be built in \(O(n+m)\)
total time~\cite{hopcroft1973algorithm,gutwenger2001linear}, decomposition
does not alter these asymptotic bounds.

\subsection{Global Communication Reachability}
\label{sec:communication_reachability}

Let the active pairs be the vertices of a directed dependency graph
\(\Gamma_{\DA}(G)\). It has an arc \(p\to q\) when state \(p\) is a child in
the update of \(q\). A path of length \(k\) means that information from its
source can affect its destination within \(k\) further rounds.

\begin{proposition}[Global communication and latency]
  \label{prop:global_communication}
  If \(G\) is connected, then \(\Gamma_{\DA}(G)\) is strongly connected.
  Moreover, for active \(p=(u,v)\) and \(q=(x,y)\),
  \[
    \operatorname{dist}_{\Gamma_{\DA}}(p,q)
    \leq 2\min_{\substack{a\in\{u,v\}\\b\in\{x,y\}}}
    \operatorname{dist}_{G}(a,b)+2
    \leq 2\operatorname{diam}(G)+2.
  \]
\end{proposition}
\begin{proof}[Proof sketch]
  A degenerate triple connects an active pair with either endpoint self-pair
  in one step, and a native edge connects its two endpoint self-pairs in two
  steps; concatenating these paths gives the \(O(n)\) communication-latency
  bound (which bounds reachability rather than stabilization rounds; full proof
  in Appendix~A.2).
\end{proof}

\subsection{Expressive Power}\label{sec:expressivity_analysis}

\begin{lemma}[Exact extraction of the 1-WL channel]
  \label{lem:da_dominates_one_wl}
  Let \(c_v^{(\ell)}\) be the 1-WL color of \(v\) after \(\ell\) rounds. For
  every \(\ell\geq0\), the DA color \(\chi_{v,v}^{(2\ell)}\) determines
  \(c_v^{(\ell)}\).
\end{lemma}
\begin{proof}[Proof sketch]
  Because each update keeps the previous color, equality and native adjacency
  remain identifiable. For an edge \(\{v,u\}\), the update of \((v,u)\) has
  unique (self-pair, edge-pair) and (edge-pair, self-pair) messages from pivots
  \(v\) and \(u\). Injectivity therefore lets us recover the two endpoint
  self-pair colors. In the next update of \((v,v)\), the native-edge tag
  filters out any non-edge pivots added by an S/R-piece. Decoding the remaining
  messages recovers exactly the 1-WL multiset of neighbor colors (full
  induction in Appendix~A.3).
\end{proof}

\begin{theorem}[Strict dominance over 1-WL]
  \label{thm:strictly_above_one_wl}
  Every pair of graphs distinguished by 1-WL is distinguished by stable
  DA-2-FWL, and some graphs distinguished by DA-2-FWL are not distinguished by
  1-WL.
\end{theorem}
\begin{proof}[Proof sketch]
  Lemma~\ref{lem:da_dominates_one_wl} gives an identifiable 1-WL channel, and
  equality tags identify its self-pairs in the graph readout. For strictness,
  compare the triangular prism with \(K_{3,3}\): both are 3-regular on six
  vertices (indistinguishable by 1-WL) and triconnected (so DA-2-FWL retains
  the dense domain), yet one round separates them via common-neighbor counts on
  adjacent pairs (details in Appendix~A.4).
\end{proof}

Beyond 1-WL, we characterize an infinite graph family on which DA-2-FWL
preserves the exact stable distinguishing power of Dense-2-FWL at any size.

\begin{proposition}[Dense-2-FWL equivalence for treewidth \(\leq 2\)]
  \label{prop:treewidth_two}
  If finite simple undirected graphs \(G\) and \(H\) have no R-skeletons (in
  particular, treewidth at most 2), then stable DA-2-FWL distinguishes \(G\)
  and \(H\) if and only if Dense-2-FWL does.
\end{proposition}
\begin{proof}[Proof sketch]
  We prove the stronger property that stable DA-2-FWL identifies every R-free
  graph up to isomorphism, which implies equivalence with Dense-2-FWL.
  Treewidth-\(\leq 2\) graphs exclude R-skeletons (min-degree-3 minors) and
  split into S-cycles, P-poles, bridges, and cut vertices. Synchronous peeling
  of S-piece clique certificates (boundary \(\leq 2\)) from stable colors
  recovers S-piece multiplicities, native edges, and virtual interfaces,
  reconstructing the graph up to isomorphism (full proof in Appendix~A.5).
\end{proof}

This stable binary-distinction guarantee covers 100\% of COX2 (467) and DHFR
(756)~\cite{morris2020tudataset}, 99.6\% of ZINC-12k, 90.4\% of QM9, and 94.9\%
of Peptides-func~\cite{dwivedi2022long} (Appendix~H.1).

\section{Neural Instantiation: DA-PPGN}
\label{sec:implementation}

DA-PPGN uses the same active pairs and retained triples as DA-2-FWL. Following
CoSp-PPGN~\cite{chen2026connectivityguided}, it replaces discrete colors and
injective hashes with vectors, MLPs, and sum aggregation. For each retained
triple \((u,t,v)\), its message is
\[
  \MLP_1(\vx_{u,t})\odot\MLP_2(\vx_{t,v}),
\]
where \(\odot\) is element-wise multiplication. For each target, DA-PPGN sums
over its permitted pivots, applies a stabilized signed square root%
~\cite{ma2023graph}, and updates the state with a residual MLP. Pair inputs use either \([\I,\A]\) or normalized adjacency powers; node
features appear on self-pairs and edge features on native-edge pairs (pole
pairs receive no virtual-edge feature and carry edge features only when they
are also native edges). The readout
separately sums diagonal and off-diagonal states, optionally normalizes the
latter by \(1/|V|\), and concatenates the results (full equations and settings
in Appendix~C).

DA-PPGN is a neural counterpart, not an exact implementation, of the idealized
refinement. Finite width and depth need not realize injective hashing or reach
stability. The theory and neural experiments therefore support separate
claims.

\section{Experiments}
\label{sec:experiments}

We write \emph{Dense-2-FWL}, \emph{CoSp-2-FWL}, and \emph{DA-2-FWL} for exact
refinement, and \emph{PPGN}, \emph{CoSp-PPGN}~\cite{chen2026connectivityguided},
and \emph{DA-PPGN} for neural models.
For a fair comparison with CoSp-PPGN, DA-PPGN uses the same dataset-specific
architecture, hyperparameters, data splits, and training protocol, with no
DA-specific tuning or model-size change. PPGN and DA-PPGN prediction runs
follow the same task-level settings, and efficiency runs are matched (full
datasets, splits, hyperparameters, provenance, and hardware in Appendices~C
and~F).

\subsection{Exact-Refinement Expressivity}
\label{sec:exact_refinement_experiments}

We first compare Dense-2-FWL and DA-2-FWL after refinement stabilizes on CSL,
RingTransfer~\cite{bodnar2021weisfeiler_go_cellular}, and
BREC~\cite{wang2024empirical}. These benchmarks respectively test class
separation, transfer of marked information around a ring, and pairwise graph
distinction. Pairwise comparisons use collision-free joint canonical
recoloring (exact success criteria in Appendix~D).

DA-2-FWL matches Dense-2-FWL on all three benchmarks. Both methods separate all
ten CSL classes, solve all five evaluated RingTransfer sizes, and distinguish
270 of the 400 BREC pairs. They also make the same stable binary decision on
every BREC pair. CSL and RingTransfer contain only cycles, for which
Proposition~\ref{prop:complete_local_domain} predicts equality with
Dense-2-FWL (category-level results in Appendix~E).

These aggregate results do not show what happens when DA-2-FWL actually removes
interactions. We therefore enumerate all connected unlabeled graphs with at
most eight vertices and select every pair that 1-WL cannot distinguish,
Dense-2-FWL can distinguish, and DA-2-FWL strictly sparsifies on both sides.
Selection does not depend on the DA-2-FWL outcome; the resulting 140 pairs
include 39 pairs with a cut vertex on at least one side and 101 pairs with
separation pairs on both sides.

We also construct two controlled families from the 144 pairs in our enumerated
triconnected-core population that 1-WL cannot distinguish but Dense-2-FWL can.
The cut-vertex family attaches one leaf to every core vertex. The two-vertex
family subdivides every core edge once. The latter graphs remain biconnected,
so CoSp-2-FWL retains the Dense-2-FWL domain; any further reduction must come
from the SPQR decomposition.

\begin{table*}[t]
  \centering
  \small
  \setlength{\tabcolsep}{5.0pt}
  \begin{tabular}{@{}lrrrrrr@{}}
    \toprule
    & & Dense-2-FWL+ / & Stable & CoSp-2-FWL & DA-2-FWL & DA-2-FWL \\
    Population & Pairs & DA-2-FWL+ & agreement & pair / triple red. & pair red. & triple red. \\
    \midrule
    Exhaustive small graphs, \(n\leq 8\) & 140 & 140 / 140 & 140 / 140
      & 0.0\% / 8.6\% & \textbf{33.9\%} & \textbf{57.7\%} \\
    BREC & 400 & 270 / 270 & 400 / 400
      & 0.0\% / 0.0\% & \textbf{17.9\%} & \textbf{20.4\%} \\
    Cut-vertex control & 144 & 144 / 144 & 144 / 144
      & 0.0\% / 73.8\% & \textbf{65.6\%} & \textbf{86.1\%} \\
    Two-vertex control & 144 & 144 / 144 & 144 / 144
      & 0.0\% / 0.0\% & \textbf{75.4\%} & \textbf{94.3\%} \\
    \bottomrule
  \end{tabular}
  \caption{Stable distinction outcomes and domain reductions.
    ``+'' counts pairs distinguished at stability. Reductions use aggregate
    retained counts relative to Dense-2-FWL; larger reductions are in bold.
    The exhaustive small-graph population is selected by strict DA-2-FWL
    domain reduction (39 pairs have a cut vertex on at least one side and 101
    have separation pairs on both sides), so CoSp-2-FWL retains all pairs while
    reducing aggregate triples by 8.6\%. CoSp-2-FWL also distinguishes every
    pair in both controlled families.}
  \label{tab:exact_sparse_preservation}
\end{table*}

Table~\ref{tab:exact_sparse_preservation} shows that DA-2-FWL and Dense-2-FWL
make the same stable distinction decision on every evaluated pair. On the
exhaustive small-graph population, DA-2-FWL distinguishes all 140 pairs
distinguished by Dense-2-FWL while removing 33.9\% of active pairs and 57.7\%
of triples, compared with 0.0\% and 8.6\% for CoSp-2-FWL. On BREC, the methods
agree on all 400 pairs while DA-2-FWL removes 17.9\% of pairs and 20.4\% of
triples. The outcomes remain unchanged under each of 32 tested relabelings per
graph, and every paired reliability control in the official BREC split remains
indistinguishable.

At four rounds, five CFI pairs have one-sided outcomes---two DA-2-FWL-only and
three Dense-2-FWL-only---but the methods agree by round eight. Across all 400
BREC pairs, DA-2-FWL takes slightly more mean rounds to stabilize than
CoSp-2-FWL and Dense-2-FWL (4.20 vs.\ 3.82 and 3.81), yet still evaluates
about 23\% fewer cumulative pair--pivot interactions (649.7M vs.\ 843.0M and
843.6M; no higher than CoSp-2-FWL on 396/400 pairs). In the two-vertex
control, CoSp-2-FWL retains the Dense-2-FWL domain, whereas DA-2-FWL removes
75.4\% of pairs and 94.3\% of triples while preserving all 144 distinctions.

\subsection{Neural Evaluation Setup}

We evaluate DA-PPGN on substructure counting%
~\cite{chen2020graph,zhao2021from,huang2022boosting}, twelve QM9 molecular
targets%
~\cite{ramakrishnan2014quantum,wu2018moleculenet}, ZINC molecular regression%
~\cite{dwivedi2023benchmarking}, and four TUD graph-classification datasets%
~\cite{morris2020tudataset}. Matched efficiency runs execute on an NVIDIA
RTX~4090 GPU using identical architectures, splits, and batch sizes (e.g.,
10 layers, width 80, batch size 32 on ZINC-12k and 128 on QM9), averaging 20
synchronized epochs in the main matched campaign (Appendix~G) and verified
across five isolated processes with 20 warm-up and 200 measured epochs
(Appendix~H.2). Counting uses \([\I,\A]\) and sum pooling; graph-level tasks
use normalized adjacency powers and node-normalized off-diagonal pooling.

\subsection{Empirical Efficiency}
\label{sec:empirical_efficiency}

Table~\ref{tab:efficiency} reports comparisons under the same architecture,
hardware, data splits and batch settings.
Across the six datasets with CoSp-PPGN--DA-PPGN measurements, DA-PPGN reduces
aggregate retained-triple counts by \(72.6\%\)--\(81.9\%\), peak allocated GPU
memory by \(67.2\%\)--\(80.5\%\), preprocessing time by \(53.4\%\)--\(78.6\%\)
(Appendix~G), and mean epoch time by \(1.2\%\)--\(55.7\%\). Against PPGN on the
four datasets with matched measurements, DA-PPGN reduces peak allocated GPU
memory by \(93.8\%\)--\(97.0\%\) and mean epoch time by \(40.0\%\)--\(74.4\%\).

We separately time the block--cut and SPQR calls, excluding structural-feature
construction, retained-support generation, and tensorization. In the evaluated
runs, their combined time is smaller than both the remaining DA-PPGN
preprocessing time and end-to-end training time. Thus, in these runs, DA-PPGN
preprocessing is dominated by feature and sparse-domain materialization rather
than by finding the separators (per-dataset values in Appendices~G and~H).

\begin{table}[t]
  \centering
  \small
  \setlength{\tabcolsep}{2.2pt}
  \begin{tabular}{@{}lrrrr@{}}
    \toprule
    Dataset & Triples \(\downarrow\) & Memory \(\downarrow\)
      & Preproc.\ \(\downarrow\) & Epoch \(\downarrow\) \\
    \midrule
    QM9          & 80.2\% & 80.5\% & 53.4\% & 13.3\% \\
    FRANKENSTEIN & 79.7\% & 67.2\% & 65.3\% & 23.9\% \\
    NCI1         & 81.9\% & 77.7\% & 72.6\% & 41.4\% \\
    NCI109       & 81.9\% & 76.7\% & 72.6\% & 41.3\% \\
    ENZYMES      & 80.9\% & 78.6\% & 78.6\% & 55.7\% \\
    ZINC-12k     & 72.6\% & 74.7\% & 55.0\% & 1.2\% \\
    \bottomrule
  \end{tabular}
  \caption{DA-PPGN reductions relative to CoSp-PPGN in matched RTX~4090 runs.
    Triple reductions use aggregate retained counts, memory is peak allocated
    GPU memory, preproc.\ is one-time dataset preprocessing (Appendix~G), and
    epoch is the mean wall-clock time per epoch over 20 epochs, including
    training and validation. ZINC timing is measured on ZINC-12k (ZINC-250k
    shares nearly identical decomposition statistics; Appendix~H.1).}
  \label{tab:efficiency}
\end{table}

Five-process repeated runs (20 warm-up + 200 epochs; Appendix~H.2) confirm
consistent memory and epoch-time reductions across all six datasets with low
inter-process variance. Profiling 20 training batches explains why wall-time
gains trail triple reductions on small graphs: on QM9, cutting triples by
80.1\% reduces GPU kernel time by 74.6\% (518.0 to 131.5\,ms), whereas
CPU-side batch preparation drops only 8.8\% (340 to 310\,ms), limiting
wall-time reduction to 11.1\% (0.553 to 0.492\,s); on ZINC-12k, GPU kernel
time drops 59.7\% (233.81 to 94.29\,ms) while wall time shifts from 0.801 to
0.782\,s (Appendix~H.4).

Separation pairs also remove substantial work on larger graphs: on a 640-node subdivided prism (256-node R-skeleton) and a
528-node subdivided \(K_{32}\), DA-2-FWL cuts pairs/triples by 83.5\%/93.6\%
and 98.7\%/99.97\% over CoSp-2-FWL, and across 15,535 Peptides-func graphs
(mean 151, max 444 nodes), 87.5\% have no S/R-piece above 6 nodes and 94.9\%
have no R-piece (Appendix~H.1).

\subsection{Predictive Fidelity}

\begin{table}[t]
  \centering
  \small
  \setlength{\tabcolsep}{4.0pt}
  \begin{tabular}{@{}lrrr@{}}
    \toprule
    Target & PPGN & CoSp-PPGN & DA-PPGN \\
    \midrule
    \(\mu\) & 0.332 & 0.335 & \textbf{0.324} \\
    \(\alpha\) & 0.200 & \textbf{0.185} & 0.194 \\
    \(\varepsilon_{\mathrm{HOMO}}\) & 0.0024 & \textbf{0.0021} & \textbf{0.0021} \\
    \(\varepsilon_{\mathrm{LUMO}}\) & 0.0023 & \textbf{0.0021} & \textbf{0.0021} \\
    \(\Delta\varepsilon\) & 0.0033 & \textbf{0.0030} & 0.0031 \\
    \(\langle R^2\rangle\) & 16.24 & \textbf{12.82} & 12.86 \\
    ZPVE & \textbf{0.0001} & \textbf{0.0001} & \textbf{0.0001} \\
    \(U_0\) & 0.0111 & 0.0194 & \textbf{0.0084} \\
    \(U\) & 0.0118 & 0.0214 & \textbf{0.0084} \\
    \(H\) & 0.0127 & 0.0160 & \textbf{0.0123} \\
    \(G\) & 0.0128 & 0.0164 & \textbf{0.0115} \\
    \(C_v\) & 0.0859 & \textbf{0.0768} & 0.0772 \\
    \bottomrule
  \end{tabular}
  \caption{Reported QM9 test-MAE point estimates under baseline-matched
    settings (lower is better; best value per target in bold). Each row is
    rounded to the finest decimal precision shared across all three methods.}
  \label{tab:qm9_prediction}
\end{table}

\begin{table}[t]
  \centering
  \small
  \setlength{\tabcolsep}{0.7mm}
  \begin{tabular}{@{}llccc@{}}
    \toprule
    Dataset & Metric & PPGN & CoSp-PPGN & DA-PPGN \\
    \midrule
    ZINC-12k  & MAE \(\downarrow\)
      & \(0.055{\pm}0.002\) & \(\mathbf{0.050}{\pm}0.001\)
      & \(\mathbf{0.050}{\pm}0.002\) \\
    ZINC-250k & MAE \(\downarrow\)
      & \(0.020{\pm}0.002\) & \(\mathbf{0.018}{\pm}0.002\)
      & \(\mathbf{0.018}{\pm}0.002\) \\
    FRANK. & Acc.\ \(\uparrow\)
      & OOM & \(76.60{\pm}1.59\) & \(\mathbf{77.27}{\pm}1.34\) \\
    NCI1 & Acc.\ \(\uparrow\)
      & \(84.57{\pm}2.00\) & \(85.11{\pm}1.43\)
      & \(\mathbf{85.18}{\pm}0.97\) \\
    NCI109 & Acc.\ \(\uparrow\)
      & \(\mathbf{84.47}{\pm}1.22\) & \(83.77{\pm}1.36\)
      & \(84.08{\pm}1.53\) \\
    ENZYMES & Acc.\ \(\uparrow\)
      & OOM & \(\mathbf{63.67}{\pm}8.52\) & \(60.83{\pm}5.64\) \\
    \bottomrule
  \end{tabular}
  \caption{Graph-level prediction under matched baseline settings
    (mean\(\pm\)standard deviation; best mean per dataset in bold). ZINC
    reports MAE and TUD reports accuracy (\%); OOM is the PPGN run at batch
    size 32 on the RTX~4090.}
  \label{tab:graph_prediction}
\end{table}

Tables~\ref{tab:qm9_prediction} and~\ref{tab:graph_prediction} provide
descriptive fidelity checks against PPGN and CoSp-PPGN. In the aligned point
estimates, DA-PPGN matches or improves on PPGN on all twelve QM9 targets and on
CoSp-PPGN on eight. On both ZINC benchmarks, DA-PPGN and CoSp-PPGN match in
rounded mean MAE, while TUD accuracy is mixed: on ENZYMES, DA-PPGN trades a
2.84-percentage-point mean accuracy drop (60.83\(\pm\)5.64\% vs.\ CoSp-PPGN's
63.67\(\pm\)8.52\%) for 78.6\% lower peak GPU memory (2.60 vs.\ 12.12\,GB) and
55.7\% shorter epoch time (0.29 vs.\ 0.65\,s). Under the normalized counting
protocol (Appendix~I.1), DA-PPGN achieves MAE below \(0.01\) on eight of nine
targets.

For context against literature-reported MPNN baselines on
ZINC-12k~\cite{luo2025classic}, even 12-layer enhanced models trained for
2,000 epochs with random-walk structural encodings (RWSE)---GCN+
(\(0.076{\pm}0.009\), RWSE-32) and GIN+ (\(0.065{\pm}0.004\), RWSE-20)---as
well as their variants without positional encodings (\(0.127{\pm}0.010\) and
\(0.123{\pm}0.014\)) remain above DA-PPGN's MAE (\(0.050{\pm}0.002\)), which
inherits CoSp-PPGN's normalized adjacency-power pair channels (\(q{=}22\),
Appendix~C) without adding SPQR or decomposition encodings; because
\citet{luo2025classic} evaluate under GraphGPS on RTX~3090 GPUs, we report
only their published test MAE rather than cross-hardware timings.

To test whether SPQR pieces outperform arbitrary sub-block splits, we randomly
partitioned each CoSp-PPGN block on ZINC-12k across three paired seeds
(2,000 epochs) using either a DA-matched chunk budget (\emph{random\_budget}) or
fixed 8-node chunks (\emph{random\_fixed}), keeping native edges and identical
initialization (Appendix~I.3). Despite retaining 7.3\% and 10.8\% more triples
at nearly identical epoch time (within 1\%) and peak memory (0.45--0.47\,GB),
\emph{random\_budget} (0.0860\(\pm\)0.0054) and \emph{random\_fixed}
(0.0774\(\pm\)0.0031) incur substantially higher test MAE than DA-PPGN on the
same three paired seeds (0.0488\(\pm\)0.0012; cf.\ 0.050\(\pm\)0.002 over the
full seed set in Table~\ref{tab:graph_prediction}), and non-canonical random
splits break isomorphism invariance.

\section{Related Work}
\label{sec:related_work}

The WL hierarchy is a standard framework for describing GNN expressivity%
~\cite{furer2017combinatorial,immerman2019span,kiefer2020weisfeilerleman}.
MPNNs are bounded by 1-WL~\cite{xu2018powerful,morris2018weisfeiler,
barcelo2020logical}, while higher-order tuple models gain expressive power at
greater cost%
~\cite{maron2019provably,besta2024demystifying,bevilacqua2021equivariant}.
Sparse FWL variants restrict tuple updates by locality%
~\cite{morris2019weisfeiler}, distance (DRFWL)~\cite{zhou2023distancerestricted},
two-pivot neighborhoods (N\(^2\)-FWL)~\cite{feng2023extending}, or graph
connectivity. Most closely related, Co-Sparsify uses the block--cut
decomposition to preserve 2-FWL expressivity while leaving each biconnected
block dense~\cite{chen2026connectivityguided}. DA-2-FWL extends this principle
to separation pairs via canonical SPQR decomposition~\cite{hopcroft1973algorithm,
dibattista1996spqr,gutwenger2001linear}, adapting storage and interaction counts
to individual retained pieces.

Graph decompositions have also been used to build structural features. PlanE
encodes block--cut and SPQR trees for planar graphs~\cite{dimitrov2023plane},
and \citet{chen2025enhanced} inject local-connectivity, spectral, and distance
encodings into 2-FWL GNNs. Other GNNs add substructures%
~\cite{bouritsas2020improving,chen2020graph,huang2022boosting,zhang2021nested,
feng2022powerful,bao2024homomorphism}, walks or spectra%
~\cite{dwivedi2020generalization,dwivedi2023benchmarking,lim2022sign,
black2024comparing}, or learned cells~\cite{bodnar2021weisfeiler_go_topological}.
DA-2-FWL does not add decomposition nodes, cells, or pair encodings; it uses
decomposition solely to allocate which pair--pivot interactions are computed.

\section{Limitations}\label{sec:discussion}

DA-2-FWL does not guarantee subcubic updates: long cycles and large R-pieces
still incur cubic work, and CPU-side batch overhead can limit end-to-end
speedups on small graphs. Our expressivity guarantees---strict dominance over
1-WL and Dense-2-FWL equivalence on R-free (including treewidth-\(\leq 2\))
graphs---apply to idealized injective refinement at stability, not to
finite-depth DA-PPGN. General equivalence to Dense-2-FWL outside R-free graphs
remains unproved, downstream accuracy exhibits task-dependent trade-offs such
as ENZYMES, and our ZINC-12k comparison against classic MPNNs relies on
literature-reported MAE rather than same-hardware reruns.

\section{Conclusion}\label{sec:conclusion}

DA-2-FWL introduces a structural allocation principle for higher-order graph
learning: compute densely inside canonical S/R pieces and communicate through
ordinary pair states at shared cut vertices and separation pairs. It provides
piece-adaptive complexity, within-piece domain completeness, global
reachability, strict dominance over 1-WL, and stable Dense-2-FWL equivalence on
graphs of treewidth at most 2. Empirically, stable DA-2-FWL matches Dense-2-FWL
on every evaluated benchmark while cutting cumulative interactions, and matched
DA-PPGN runs consistently lower peak GPU memory with dataset-dependent epoch
speedups and competitive predictive fidelity.

\section*{Acknowledgments}
This work was supported by the Science and Technology Development Fund Macau
SAR (0003/2023/RIC, 0052/2023/RIA1, 0011/2025/RIC, 001/2024/SKL for
SKL-IOTSC). This work was performed in part at SICC which is supported by
SKL-IOTSC, University of Macau. This research was also supported by the
National Natural Science Foundation of China under Grant 62402325.

\bibliography{reference_aaai}

\clearpage
\appendix

\section{Additional Proofs}

\subsection{Isomorphism Invariance, Domain Completeness, and Complexity}

\paragraph{Isomorphism invariance (Proposition~1).}
Because block--cut and normalized SPQR decompositions commute with graph
isomorphisms, any label-preserving isomorphism \(\pi:G\to H\) maps
\(\mathcal C_{\SR}(G)\) and \(\mathcal I_2(G)\) bijectively to
\(\mathcal C_{\SR}(H)\) and \(\mathcal I_2(H)\), preserving the support sets
\(\mathcal P_1,\mathcal P_2,\mathcal P_3\) in Eq.~(1) of the main paper.
Consequently, \(\pi\) induces bijections on the retained triples
\(\mathcal T_{\DA}\), active pairs \(\mathcal A_{\DA}^{\mathrm{pair}}\), and
pivot sets \(\mathcal N_{\DA}\). Equality
\(\chi_{u,v}^{(\ell)}=\chi_{\pi(u),\pi(v)}^{(\ell)}\) for all \(\ell\ge 0\)
follows by induction from the isomorphism-invariant initialization and multiset
aggregation, and the multiset readout yields \(\eta_{\DA}(G)=\eta_{\DA}(H)\).

\paragraph{Within-piece domain completeness (Proposition~2).}
For any S- or R-piece \(D\in\mathcal C_{\SR}(G)\), every subset of \(V(D)\) of
size 1, 2, or 3 belongs to \(\mathcal P_1(G)\), \(\mathcal P_2(G)\), or
\(\mathcal P_3(G)\), respectively. Eq.~(2) therefore retains every ordered
triple in \(V(D)^3\), giving \(\mathcal T_{\DA}(G)\cap V(D)^3=V(D)^3\).

\paragraph{Decomposition-adaptive complexity (Proposition~3).}
Supports of sizes 1, 2, and 3 generate 1, 6, and 6 ordered triples,
respectively, and set union eliminates duplicates across overlapping pieces.
Every pair projected from a three-vertex support already lies in
\(\mathcal P_2(G)\), so the active domain consists of the \(n\) self-pairs and
both orientations of each two-vertex support:
\(|\mathcal A_{\DA}^{\mathrm{pair}}(G)|=n+2|\mathcal P_2(G)|\) and
\(|\mathcal T_{\DA}(G)|=n+6|\mathcal P_2(G)|+6|\mathcal P_3(G)|\).
By linear-size SPQR accounting (the total number of real and virtual edges
across all SPQR skeletons is \(O(m)\)),
\(\sum_{D\in\mathcal C_{\SR}(G)}|V(D)|=O(n+m)\) when each pole is counted once
per incident skeleton. A piece \(D\) of size \(s_D=|V(D)|\) contributes at most
\(O(s_D^2)\) pairs and \(O(s_D^3)\) triples. Using \(s_D^2\le s_{\max}s_D\) and
\(s_D^3\le s_{\max}^2s_D\), summing over all \(D\in\mathcal C_{\SR}(G)\), and
adding native edges, exposed pole pairs, and singletons yields
\(O(s_{\max}(n+m)+m+n)\) pairs and \(O(s_{\max}^2(n+m)+m+n)\) triples (where the
\(+m+n\) term covers graphs with \(s_{\max}=0\), such as trees); intersecting
with \(V^2\) and \(V^3\) supplies the \(n^2\) and \(n^3\) caps. Moreover, inside a single block \(B\),
the exact count of removed distinct-vertex triples is
\(6\bigl(\binom{|V(B)|}{3}-|\bigcup_{D\in\mathcal C_{\SR},\,D\subseteq B}[V(D)]^3|\bigr)\),
which can be cubic in \(|V(B)|\).

\subsection{Global Communication and Latency (Proposition~4)}

Communication follows from two simple facts. First, consider any retained
two-vertex support \(\{u,v\}\). Its six ordered triples contain the dependency
cycle
\[
  (u,u)\longrightarrow(u,v)\longrightarrow(v,v)
  \longrightarrow(v,u)\longrightarrow(u,u),
\]
induced by \((u,u,v)\), \((v,u,v)\), \((v,v,u)\), and \((u,v,u)\).
Thus the two oriented pair states and the two endpoint self-pairs can all
reach one another. Every active non-self pair lies in such a retained
two-vertex support, including pairs projected from a three-vertex support, so
it communicates with both endpoint self-pairs.

Second, every input edge is retained. A graph path of length \(d\) therefore
induces a dependency path of length at most \(2d\) between its endpoint
self-pairs. An active source pair reaches an endpoint self-pair in at most one
step, and an endpoint self-pair reaches the target pair in at most one step.
Hence, for active \(p=(u,v)\) and \(q=(x,y)\),
\[
  \operatorname{dist}_{\Gamma_{\DA}}(p,q)
  \leq
  2\min_{\substack{a\in\{u,v\}\\b\in\{x,y\}}}
    \operatorname{dist}_{G}(a,b)+2
  \leq2\operatorname{diam}(G)+2.
\]
This proves strong connectivity and the latency bound. It bounds how quickly
information can propagate; it does not bound refinement time or reconstruct
an omitted dense interaction.

\subsection{Exact 1-WL Simulation (Lemma~5)}

Every DA-2-FWL update keeps the previous color. Therefore the initial atomic type is
recoverable at every round. In particular, \(\chi_{a,b}^{(r)}\) determines
\[
  \tau(\chi_{a,b}^{(r)})
  =\bigl(\mathbf 1[a=b],\mathbf 1[\{a,b\}\in E]\bigr)
\]
at every round \(r\). These two tags let us identify the 1-WL messages exactly,
even when an S/R-piece adds non-edge pivots.

We now show that two DA-2-FWL rounds simulate one 1-WL round. Specifically, we prove
by induction that the color of \((v,v)\) after \(2\ell\) DA-2-FWL rounds determines
the color of \(v\) after \(\ell\) 1-WL rounds. Initialization gives the base
case. For the induction step, set \(j=2\ell\). For every input edge
\(\{v,u\}\), the update of \((v,u)\) contains
\[
  (\chi_{v,v}^{(j)},\chi_{v,u}^{(j)})
  \quad\text{and}\quad
  (\chi_{v,u}^{(j)},\chi_{u,u}^{(j)}),
\]
from pivots \(v\) and \(u\), respectively. Their atomic-type patterns,
(self-pair, edge-pair) and (edge-pair, self-pair), uniquely identify them.
Because the multiset encoding is injective, \(\chi_{v,u}^{(j+1)}\) therefore
determines the ordered endpoint colors
\((\chi_{v,v}^{(j)},\chi_{u,u}^{(j)})\).

For every permitted pivot \(t\), the next update of \((v,v)\) receives
\[
  (\chi_{v,t}^{(j+1)},\chi_{t,v}^{(j+1)}).
\]
Both child colors retain the native-edge tag exactly when \(t\in N_G(v)\).
We can therefore remove every non-neighbor pivot and decode the endpoint
colors from the remaining messages. Multiplicities are preserved, so
\(\chi_{v,v}^{(j+2)}\) determines exactly
\[
  \chi_{v,v}^{(j)}
  \quad\text{and}\quad
  \multiset{\chi_{u,u}^{(j)}\mid u\in N_G(v)}.
\]
By the induction hypothesis, these are exactly the root color and neighbor
multiset required by the next 1-WL update.

\subsection{Strictly More Expressive Than 1-WL (Theorem~6)}

The decoder proves that DA-2-FWL preserves every 1-WL distinction. Indeed, equality
tags identify self-pairs in the graph readout, so the simulated vertex colors
can be read out directly. To prove strictness, compare the triangular prism
with \(K_{3,3}\). Both are connected, 3-regular graphs on six vertices, so
1-WL cannot distinguish them. Both are also triconnected, so DA-2-FWL retains their
full local pair--pivot domains. In the first update, an adjacent pair can count
the common neighbors of its endpoints. A triangular-prism edge on a triangle
has one common neighbor, whereas every edge of \(K_{3,3}\) has none. The two
pair-color multisets therefore differ, and the distinction persists to
stability.

\subsection{Dense-2-FWL Equivalence on R-Free Graphs (Proposition~7)}

We prove Proposition~7 of the main paper: for any two finite simple undirected
graphs \(G\) and \(H\) whose SPQR decompositions contain no R-skeleton (which
includes all graphs of treewidth at most 2), stable DA-2-FWL distinguishes
\(G\) and \(H\) if and only if Dense-2-FWL does. In fact, DA-2-FWL identifies
every R-free graph up to isomorphism, so equal stable DA-2-FWL signatures imply
\(G\cong H\), while the converse holds by isomorphism invariance.

\paragraph{Step 1: Absence of R-skeletons and clique structure of the active-pair graph.}
Every R-skeleton is a 3-connected minor of the input graph and therefore has
minimum degree at least 3. Because graphs of treewidth at most 2 and all of
their minors are 2-degenerate, they contain no R-skeletons. Their block--cut
and normalized SPQR decompositions therefore consist solely of S-cycles,
P-pole pairs, bridges, cut vertices, and isolated vertices.

Let \(K\) be the undirected auxiliary graph on \(V\) whose edges are the
non-diagonal active pairs of DA-2-FWL; \(K\) turns each S-piece into a clique
and keeps every bridge. In the decomposition tree, the bags containing any
vertex form a connected subtree, so by the Helly property every triangle in
\(K\) lies inside one S-piece and contributes a retained DA-2-FWL triple.
Hence the maximal cliques of \(K\) of size at least 3 are exactly the S-pieces,
and distinct S-pieces intersect in at most two vertices. Because DA-2-FWL
retains all degenerate triples on active pairs, every pair's stable color
determines its endpoint self-pair colors; for any diagonal-color-defined active
vertex set \(L\), the retained joint messages of an active pair \((u,v)\)
determine \(J_L(u,v)=|N_K[u]\cap N_K[v]\cap L|\) without omitting any common
neighbor in \(K\).

\paragraph{Step 2: Synchronous peeling and S-piece registration from stable colors.}
Define a synchronous elimination process over rounds \(h=0,1,\dots\) starting
from \(L_0=V\). At round \(h\), let \(D_h(x)=N_K[x]\cap L_h\) and let
\(X_h(x)=\{y\in D_h(x)\mid D_h(y)=D_h(x)\}\) be the class of vertices sharing
\(x\)'s live closed neighborhood. First, whenever \(D_h(x)\) is a clique of size
at least 3 with boundary size \(|D_h(x)\setminus X_h(x)|\le 2\), we register
the clique \(D_h(x)\) and mark its certificate class \(X_h(x)\) for deletion
(note that this rule automatically covers 3-vertex S-pieces whenever an
interior vertex has live degree 2 in \(K\), because its closed neighborhood is
that 3-clique). Second, we also mark for deletion all vertices of live degree
at most 2 that do not belong to any clique registered in round \(h\) (such as
bridge endpoints, isolated vertices, or peeled remainders). All marked vertices
are deleted simultaneously to form \(L_{h+1}\). The boundary condition
\(|D_h(x)\setminus X_h(x)|\le 2\) prevents prematurely registering residual
sub-cliques of an S-piece that still has multiple active interfaces.

Each predicate is a function of the fixed stable DA-2-FWL colors by induction
on \(h\): self-pair messages determine \(|D_h(x)|\), pair messages determine
\(J_{L_h}(x,y)\), \(D_h(x)\) is a clique iff \(J_{L_h}(x,y)=|D_h(x)|\) for all
\(y\in D_h(x)\), and within a clique \(D_h(y)=D_h(x)\) iff
\(|D_h(y)|=|D_h(x)|\), which determines \(|X_h(x)|\). Thus each vertex's
deletion round, certificate status, registration round \(r_U\), and certificate
class size \(|X_U|\) are common color functions across graphs. Every S-piece
\(U\) (including every 3-vertex S-piece) remains intact until its first vertex
is deleted via clique registration, where maximality forces \(D_h(x)=U\); after
registration at most two vertices of \(U\) remain live, so each S-piece is
registered exactly once, and leaf bags of the live decomposition tree guarantee
termination.

\paragraph{Step 3: Recovering S-piece multiplicities, native edges, and virtual interfaces.}
For each active pair \((a,b)\), sum the weight \(1/|X_U|\) over all retained
pivots \(x\) that belong to a registered certificate class \(X_U\) with \(a,b\)
still live at the start of round \(r_U\). Because every S-piece \(U\)
containing \(\{a,b\}\) is registered exactly once and is intact at round
\(r_U\), all \(|X_U|\) certificates are valid pivots contributing total weight
1, and no other S-piece contributes. This sum therefore equals the exact number
\(m_{\mathrm S}(a,b)\) of S-pieces containing \(\{a,b\}\), which together with
the native-edge tag in the atomic color distinguishes native edges, virtual
pole interfaces, and bridges from stable DA-2-FWL colors alone.

\paragraph{Step 4: Tree-guided reconstruction and graph isomorphism.}
Starting from equal stable DA-2-FWL signatures \(\eta_{\DA}(G)=\eta_{\DA}(H)\),
the recursive color functions above yield identical piece-type multiplicities
at every matched cut vertex and pole pair. Within any registered S-piece \(U\),
the cycle edges of its S-skeleton are uniquely identified inside the clique
\(K[U]\) as those pairs \(\{a,b\}\subseteq U\) that are either native edges or
virtual pole interfaces. Because \(G\) is simple and R-free and normalized SPQR
trees contain no adjacent P-nodes, every P-node has at least two incident
S-pieces; hence virtual pole interfaces are characterized purely by
\(m_{\mathrm S}(a,b)\ge 2\), and by maximality of the S-skeleton no chord of
\(U\) can be a native edge or virtual interface, uniquely determining the
cyclic vertex order of \(U\) up to reversal. Traversing the decomposition tree of each connected component, we
match pieces inductively: each S-cycle is mapped around its recovered cycle
order starting from its matched entry vertex or pole pair while preserving
vertex colors, native-edge tags, and virtual-interface roles; bridges match
directly; and P-nodes reuse their already matched poles. Because each new piece
intersects the previously matched subgraph in at most one cut vertex or two
poles, local isomorphisms glue consistently across every component, and
isolated vertices match by input label. Hence \(G\cong H\), establishing that
DA-2-FWL and Dense-2-FWL make identical stable graph-distinction decisions on
all R-free (and in particular treewidth \(\le 2\)) graph pairs.

\section{Reproducible SPQR-to-Domain Construction}

The implementation uses SageMath~10.6. To make the library interface explicit,
the following procedure maps any finite simple undirected graph to the retained
S/R/P/Q domains.
\begin{enumerate}
  \item Build a Sage graph on the full input vertex set and enumerate its
        connected components.
  \item Run \texttt{blocks\_and\_cuts\_tree} on each component. Handle blocks
        of at most two vertices with the input-edge rule, and pass every larger
        block to \texttt{spqr\_tree}.
  \item For each S- or R-skeleton, retain every two- and three-vertex support
        in its vertex set.
  \item For every P-skeleton, record its two poles as an exposed pole pair but
        no larger P-internal support. Also record the endpoints of every Sage
        skeleton edge whose non-null label contains \texttt{new}, SageMath's
        virtual-edge marker. The union of these two sources captures an
        interface regardless of how the library represents it.
  \item Let \(\mathcal P_1\) contain all input vertices. Let \(\mathcal P_2\)
        contain input edges, exposed pole pairs, and all two-subsets of S/R
        vertex sets. Let \(\mathcal P_3\) contain all three-subsets of S/R
        vertex sets. Set union removes duplicates across skeletons. Generate
        all ordered triples supported by these sets, then project their target
        and child positions to obtain the active pairs.
\end{enumerate}

Isolated vertices contribute only singleton supports, and bridges contribute
their input-edge supports. Sage returns a cycle as an S-skeleton and a
triconnected block as an R-skeleton. We recover real edges from the input, so
separate real-edge Q-nodes, if present, do not change the domain. For a
reproducible representation, we write an S-cycle as the lexicographically
smaller traversal that starts at its smallest-index vertex. Rotation or
reversal does not change its support set. The released tests cover closure of
all projected child pairs, cycles, bridges, cut vertices, disconnected graphs,
and P/S/R interfaces.

\section{DA-PPGN Architecture}

DA-PPGN changes the interaction domain but keeps the CoSp-PPGN network architecture.
Let \(\widehat{\A}=\D^{-1/2}\A\D^{-1/2}\), with zero inverse degree for
isolated vertices, and \(\widehat{\A}^{0}=\I\). Structural pair channels are
\[
  \mathbf s_{u,v}=
  \begin{cases}
    [\I_{u,v},\A_{u,v}], & \text{counting},\\
    [(\widehat{\A}^{0})_{u,v},\ldots,
      (\widehat{\A}^{q})_{u,v}], & \text{graph-level tasks}.
  \end{cases}
\]
Each active pair is initialized as
\[
  \begin{aligned}
    \vx_{u,v}^{(0)}
    ={}&\phi_{\mathrm{pair}}(\mathbf s_{u,v})\\
    &+\mathbf 1[u=v]\bigl(
      \phi_{\mathrm{node}}(\mathbf f_u)
      +\phi_{\mathrm{diag}}(\mathbf s_{u,u})\bigr)\\
    &+\mathbf 1[\{u,v\}\in E]\phi_{\mathrm{edge}}(\mathbf e_{u,v}).
  \end{aligned}
\]
Thus virtual edges receive no edge features. At layer \(\ell\),
\[
  \mathbf m_{u,t,v}^{(\ell)}
  =\MLP_1^{(\ell)}(\vx_{u,t}^{(\ell-1)})
   \odot
   \MLP_2^{(\ell)}(\vx_{t,v}^{(\ell-1)}),
\]
\[
  \begin{aligned}
    \overline{\mathbf m}_{u,v}^{(\ell)}
      &=\rho_\epsilon\!\left(
        \sum_{t\in\mathcal N_{\DA}^{G}(u,v)}
          \mathbf m_{u,t,v}^{(\ell)}\right),\\
    \vx_{u,v}^{(\ell)}
      &=\vx_{u,v}^{(\ell-1)}
        +\MLP_{\mathrm{upd}}^{(\ell)}
          ([\vx_{u,v}^{(\ell-1)}\Vert
            \overline{\mathbf m}_{u,v}^{(\ell)}]).
  \end{aligned}
\]
Here,
\[
  \rho_\epsilon(x)=\operatorname{sgn}(x)
  \left(\sqrt{|x|+\epsilon}-\sqrt{\epsilon}\right),
  \qquad \epsilon=10^{-6}.
\]
For graph readout, we sum diagonal and off-diagonal states separately,
optionally scale the off-diagonal sum by \(1/|V|\), concatenate the two sums,
and apply the output MLP.

\begin{table*}[t]
  \centering
  \small
  \begin{tabular}{@{}lccccccc@{}}
    \toprule
    Task & Pair input & \(q\) & Width & Layers & Pooling & Batch
      & Epochs \\
    \midrule
    Counting & \([\I,\A]\) & -- & 32 & 8 & sum & 64 & 2000 \\
    QM9 & adj.\ powers & 8 & 80 & 10 & sum-avg & 128 & 350 \\
    ZINC-12k & adj.\ powers & 22 & 80 & 10 & sum-avg & 32 & 2000 \\
    ZINC-250k & adj.\ powers & 22 & 80 & 10 & sum-avg & 128 & 2000 \\
    TUD & adj.\ powers & 18 & 64 & 4 & sum-avg & 32 & 200 \\
    \bottomrule
  \end{tabular}
  \caption{Architecture and domain settings. DA-PPGN inherits every
    dataset-specific setting from CoSp-PPGN.}
  \label{tab:supp_arch_settings}
\end{table*}

\begin{table*}[t]
  \centering
  \small
  \setlength{\tabcolsep}{5.5pt}
  \begin{tabular}{@{}lccccccc@{}}
    \toprule
    Task & Initial LR & Minimum LR & Weight decay & Warm-up
      & Dropout & Grad.\ clip & Source \\
    \midrule
    Counting & \(10^{-3}\) & \(10^{-6}\) & \(0\) & 20 & 0 & 1.0 & CoSp-PPGN \\
    QM9 & \(10^{-3}\) & \(10^{-6}\) & \(0\) & 10 & 0 & 1.0 & CoSp-PPGN \\
    ZINC-12k & \(10^{-3}\) & \(10^{-6}\) & \(10^{-5}\) & 50 & 0 & 1.0 & CoSp-PPGN \\
    ZINC-250k & \(10^{-3}\) & \(10^{-6}\) & \(10^{-5}\) & 50 & 0 & 1.0 & CoSp-PPGN \\
    TUD & \(10^{-3}\) & \(10^{-6}\) & \(0\) & 10 & 0 & 1.0 & CoSp-PPGN \\
    \bottomrule
  \end{tabular}
  \caption{Optimization hyperparameters. All tasks use AdamW and cosine
    decay with linear warm-up; DA-PPGN performs no method-specific
    hyperparameter search or model-size adjustment.}
  \label{tab:supp_opt_hparams}
\end{table*}

Counting uses learned dummy node/edge embeddings; QM9 uses its atom-feature and
four-type bond encoders; ZINC uses categorical node/edge embeddings with
vocabulary sizes \(21/4\) for ZINC-12k and \(28/4\) for ZINC-250k; and TUD uses
linear feature encoders when attributes are present and dummy embeddings
otherwise. All configurations use zero data-loader workers and no gradient
accumulation. Regression tasks use an \(L_1\) loss; TUD uses binary
cross-entropy except for the six-class ENZYMES task, which uses cross-entropy.

\section{Exact-Refinement Evaluation Protocol}

For each graph pair, we refine both graphs with one shared, collision-free
color palette. This makes their colors directly comparable. Refinement stops
when no color class splits. A method distinguishes a pair when the two stable
graph signatures differ. For CSL, success means that stable signatures never
cross class labels. For RingTransfer, the target self-pair must separate all
five source labels at sizes 10, 20, 30, 40, and 50. We also record decisions
after 4, 8, and 10 rounds, but use only stable results for capability claims.

BREC v3 provides 32 relabelings of each side of every capability pair and 32
official reliability pairs. We accept a capability decision only if it is
unchanged across all relabelings, while every reliability pair remains
indistinguishable. All 400 pairs pass this exact-refinement reliability check.
This check mirrors the official split but does not use the neural
Hotelling-\(T^2\) statistic.

\section{Exact-Refinement Results}

\subsection{Exhaustive Small-Graph Population}

We use Sage/nauty to generate every connected unlabeled graph with
\(4,\ldots,8\) vertices. Within each order, we first form all pairs in a
nontrivial stable 1-WL class. We then retain pairs separated by stable
Dense-2-FWL and require DA-2-FWL to use strictly fewer pairs and triples than
Dense-2-FWL on both graphs. The last condition depends only on domain size, not
on the DA-2-FWL outcome.
Table~\ref{tab:supp_bounded_population} audits every selection step.

\begin{table*}[t]
  \centering
  \small
  \begin{tabular}{@{}rrrrrr@{}}
    \toprule
    \(n\) & Connected unlabeled graphs & Strict-DA graphs
      & Nontrivial 1-WL classes & 1-WL-hard Dense+ pairs
      & Evaluated sparse pairs \\
    \midrule
    4 & 6       & 4     & 0   & 0   & 0 \\
    5 & 21      & 17    & 0   & 0   & 0 \\
    6 & 112     & 94    & 3   & 3   & 2 \\
    7 & 853     & 716   & 17  & 17  & 9 \\
    8 & 11\,117 & 8\,728 & 175 & 312 & 129 \\
    \bottomrule
  \end{tabular}
  \caption{Audit of the exhaustively selected small-graph population.
    ``Strict-DA'' means that both active-pair and retained-triple counts are
    strictly smaller than Dense-2-FWL.}
  \label{tab:supp_bounded_population}
\end{table*}

\begin{table*}[t]
  \centering
  \small
  \setlength{\tabcolsep}{2.6pt}
  \begin{tabular}{@{}lrrrrrr@{}}
    \toprule
    Population & Pairs & Both & One-sided & CoSp pair/triple red.
      & DA pair red. & DA triple red. \\
    \midrule
    All exhaustive small-graph pairs & 140 & 140 & 0 & 0.0\% / 8.6\%
      & 33.9\% & 57.7\% \\
    Cut vertex on either side & 39 & 39 & 0 & 0.0\% / 31.1\%
      & 40.4\% & 65.0\% \\
    Two-separator on both sides & 101 & 101 & 0 & 0.0\% / 0.0\%
      & 31.4\% & 54.9\% \\
    \bottomrule
  \end{tabular}
  \caption{Stable Dense-2-FWL vs.\ DA-2-FWL outcomes on the exhaustive small-graph
    population. ``Both'' means distinguished by both methods; there are no
    neither outcomes because Dense-2-FWL positivity is an eligibility condition.
    CoSp-2-FWL and DA-2-FWL reductions are ratios of aggregate counts.}
  \label{tab:supp_small_graph_outcomes}
\end{table*}

\paragraph{Population composition.}
Because the exhaustive small-graph population is selected by strict DA-2-FWL
domain reduction rather than 2-connectivity, it consists of 39 pairs with a cut
vertex on at least one side and 101 pairs with a two-vertex separator on both
sides. CoSp-2-FWL therefore retains all active pairs while reducing aggregate
triples by 8.6\%, matching Table~2 of the main paper.

\subsection{Controlled Separator Mechanisms}

To isolate the effect of each separator type, we start from all 144 graph
pairs through order eight that are 3-connected, indistinguishable by stable
1-WL, and distinguished by Dense-2-FWL. Attaching one leaf to every core vertex
creates the cut-vertex family. Subdividing every core edge once creates the
two-vertex family. The second family has no cut vertices but has nontrivial
SPQR interfaces; its CoSp-2-FWL pair and triple domains equal Dense-2-FWL. Every
pair passes these structural checks.

\begin{table*}[t]
  \centering
  \small
  \begin{tabular}{@{}llrrrrr@{}}
    \toprule
    Family & Method & Distinguished & Active pairs & Retained triples
      & Pair red. & Triple red. \\
    \midrule
    Cut vertex & Dense-2-FWL & 144/144 & 72\,904  & 1\,161\,392 & -- & -- \\
               & CoSp-2-FWL  & 144/144 & 72\,904  & 304\,628   & 0.0\% & 73.8\% \\
               & DA-2-FWL    & 144/144 & 25\,096  & 161\,204   & 65.6\% & 86.1\% \\
    \midrule
    Two vertex & Dense-2-FWL & 144/144 & 168\,544 & 4\,130\,616 & -- & -- \\
               & CoSp-2-FWL  & 144/144 & 168\,544 & 4\,130\,616 & 0.0\% & 0.0\% \\
               & DA-2-FWL    & 144/144 & 41\,456  & 233\,448   & 75.4\% & 94.3\% \\
    \bottomrule
  \end{tabular}
  \caption{Mechanism control. Counts sum both graphs over all 144 pairs.
    Reductions are relative to the corresponding Dense-2-FWL totals. The
    biconnected two-vertex family is the decisive control: CoSp-2-FWL cannot
    sparsify it, whereas DA-2-FWL uses the SPQR interfaces and preserves every
    evaluated distinction.}
  \label{tab:supp_separator_mechanism}
\end{table*}

We check scaling separately on the triangular-prism versus \(K_{3,3}\) witness.
For the cut family, the parameter is the pendant-path length; for the
two-vertex family, it is the number of subdivision vertices per core edge.
Dense-2-FWL, CoSp-2-FWL, and DA-2-FWL distinguish all eight configurations, and
every structural check passes.

\subsection{BREC Stable Outcomes}

The CFI results also show why stability matters. At four rounds, 51 pairs are
distinguished by both methods, two only by DA-2-FWL, three only by Dense-2-FWL,
and 44 by neither. At eight and ten rounds, the result has stabilized to 60 distinguished
by both and 40 by neither. Fixed shallow depth therefore cannot replace stable
exact refinement.

\begin{table*}[t]
  \begin{minipage}[t]{0.44\textwidth}
    \vspace{0pt}
    \centering
    \small
    \setlength{\tabcolsep}{4.0pt}
    \begin{tabular}{@{}lrrr@{}}
      \toprule
      Family & Parameter & DA pair red. & DA triple red. \\
      \midrule
      Cut vertex & 1 & 62.5\% & 85.1\% \\
                 & 2 & 77.8\% & 94.9\% \\
                 & 4 & 88.0\% & 98.6\% \\
                 & 8 & 93.8\% & 99.6\% \\
      Two vertex & 1 & 64.0\% & 88.5\% \\
                 & 2 & 75.0\% & 94.8\% \\
                 & 4 & 81.6\% & 97.2\% \\
                 & 8 & 85.2\% & 98.1\% \\
      \bottomrule
    \end{tabular}
  \end{minipage}\hfill
  \begin{minipage}[t]{0.52\textwidth}
    \vspace{0pt}
    \centering
    \small
    \setlength{\tabcolsep}{3.0pt}
    \begin{tabular}{@{}lrrrrr@{}}
      \toprule
      Category & Pairs & Both & Neither & Pair red. & Triple red. \\
      \midrule
      Basic             & 60  & 60  & 0  & 15.4\% & 25.2\% \\
      Regular           & 100 & 50  & 50 & 0.2\%  & 0.1\% \\
      Extension         & 100 & 100 & 0  & 12.7\% & 21.4\% \\
      CFI               & 100 & 60  & 40 & 21.9\% & 22.4\% \\
      4-Vertex condition& 20  & 0   & 20 & 0.0\%  & 0.0\% \\
      Distance-regular  & 20  & 0   & 20 & 0.0\%  & 0.0\% \\
      \midrule
      Overall           & 400 & 270 & 130& 17.9\% & 20.4\% \\
      \bottomrule
    \end{tabular}
  \end{minipage}
  \caption{Controlled and BREC evidence. Left: DA-2-FWL reductions on both
    witness graphs in each scaling configuration. Right: stable BREC outcomes
    and DA-2-FWL reductions from Dense-2-FWL; all one-sided counts are zero.
    DA-2-FWL agrees with stable Dense-2-FWL on all 828 tabulated pairs: 140
    exhaustive, 288 mechanism-control,
    and 400 BREC pairs. It also agrees on the eight scaling configurations,
    reported separately. These results support the intended
    efficiency--expressiveness tradeoff without claiming general equivalence
    outside R-free graphs (Proposition~7).}
  \label{tab:supp_control_and_brec}
\end{table*}

\section{Neural Evaluation Protocol}

We follow the reported baseline protocols. They use fixed 30/20/50 percent
train/validation/test indices for Counting, an 80/10/10 split with seed 2027
for QM9, the official ZINC splits, and ten stratified TUD folds with seed 42.
Training seeds are \(1000,2000,\ldots\). Counting and QM9 targets are
standardized using only the training split.

To isolate the effect of the interaction domain, DA-PPGN uses the same
architecture, optimization hyperparameters, data splits, and training protocol
as CoSp-PPGN. We perform no DA-specific hyperparameter search or model-size
adjustment.

All experiments run on Ubuntu 22.04 LTS with an Intel Core i7-14700K CPU
(20 cores, 28 threads, up to 5.6 GHz), 64 GB of RAM, and an NVIDIA RTX~4090
with 24 GB of memory. The software stack is Python 3.12, PyTorch 2.6, PyTorch
Geometric 2.6, CUDA 12.6, and SageMath 10.6. SageMath provides the block--cut
and SPQR decompositions.

Pair and triple counts measure the stored states and message workload removed
by DA-2-FWL. Peak allocated GPU memory, preprocessing time, and epoch time measure
the realized system cost. Prediction MAE and accuracy check whether the
smaller domain remains useful under the same baseline protocol.

Preprocessing time covers all splits and includes structural features, graph
decomposition, retained pair/triple generation, and tensorization. It excludes
raw dataset loading.

\section{Matched Efficiency Measurements}

The measurements behind the main-paper efficiency table use seed 1000 and
batch size 128 for QM9 or 32 for TUD and ZINC-12k. Within each dataset, PPGN,
CoSp-PPGN, and DA-PPGN have the same parameter count and batch size. Epoch time
averages 20 complete training--validation epochs; preprocessing is measured
once, and memory is the peak CUDA allocation during training. PPGN runs out of
memory on FRANKENSTEIN and ENZYMES at batch size 32.

Triple count measures the workload defined by the architecture, not wall time
directly. CUDA executes many messages in parallel, and its speed depends on
tensor shape, sparsity, index pattern, memory access, and kernel overhead. We
therefore measure epoch time instead of inferring it from the triple count.

\begin{table*}[t]
  \centering
  \small
  \setlength{\tabcolsep}{5.0pt}
  \begin{tabular}{@{}llrrrr@{}}
    \toprule
    Dataset & Method & Preprocess (s) & Epoch (s) & Memory (GB)
      & Triples / graph \\
    \midrule
    QM9 & PPGN      & 717.88 & 57.47 & 11.81 & 6331.7 \\
        & CoSp-PPGN & 223.12 & 23.27 & 3.55  & 1078.3 \\
        & DA-PPGN   & 104.06 & 20.17 & 0.69  & 213.2 \\
    \midrule
    FRANKENSTEIN & PPGN & \multicolumn{4}{c}{OOM at batch size 32} \\
        & CoSp-PPGN & 16.31 & 1.37 & 2.30 & 2426.5 \\
        & DA-PPGN   & 5.66  & 1.04 & 0.75 & 492.4 \\
    \midrule
    NCI1 & PPGN      & 226.79 & 4.55 & 18.46 & 47556.7 \\
         & CoSp-PPGN & 37.07  & 1.99 & 2.50  & 5958.4 \\
         & DA-PPGN   & 10.16  & 1.16 & 0.56  & 1079.9 \\
    \midrule
    NCI109 & PPGN      & 226.24 & 4.49 & 14.84 & 46972.0 \\
           & CoSp-PPGN & 36.88  & 1.97 & 2.37  & 5889.5 \\
           & DA-PPGN   & 10.09  & 1.16 & 0.55  & 1063.1 \\
    \midrule
    ENZYMES & PPGN & \multicolumn{4}{c}{OOM at batch size 32} \\
            & CoSp-PPGN & 35.11 & 0.65 & 12.12 & 42159.7 \\
            & DA-PPGN   & 7.52  & 0.29 & 2.60  & 8058.3 \\
    \midrule
    ZINC-12k & PPGN      & 165.06 & 11.44 & 7.46 & 13812.5 \\
             & CoSp-PPGN & 37.86  & 6.94  & 1.84 & 2079.9 \\
             & DA-PPGN   & 17.04  & 6.86  & 0.46 & 570.4 \\
    \bottomrule
  \end{tabular}
  \caption{Complete matched measurements and OOM outcomes underlying the
    main-paper efficiency reductions (Table~3). Preprocessing includes retained
    pair/triple generation and tensorization.}
  \label{tab:supp_complete_efficiency}
\end{table*}

\section{Additional System Measurements}

\subsection{Real-Data Decomposition Statistics}

\begin{table*}[t]
  \centering
  \small
  \setlength{\tabcolsep}{2.0pt}
  \begin{tabular}{@{}lrrrrrrrr@{}}
    \toprule
    Dataset & Graphs & \(n\) 50/90 & S/P/R/Q & poles &
      \(s_{\max}\) 50/90/max & \(s_{\max}/n\) 50/90 (\%) &
      pair red. (\%) & triple red. (\%) \\
    \midrule
    QM9       & 130,831 & 18/22 & 1.59/.40/.10/12.69 & 0.60 & 4/6/9   & 23.8/35.7 & 80.9 & 80.2 \\
    FRANK.    &   4,337 & 16/26 & 2.08/.72/.07/6.97  & 0.99 & 6/6/53  & 31.6/60.0 & 77.1 & 79.7 \\
    NCI1      &   4,110 & 27/46 & 3.72/1.36/.06/12.52 & 1.60 & 6/7/36  & 23.1/35.7 & 84.2 & 81.9 \\
    NCI109    &   4,127 & 26/46 & 3.74/1.37/.07/12.29 & 1.65 & 6/7/36  & 23.1/35.3 & 84.1 & 81.9 \\
    ENZYMES   &     600 & 32/48 & 6.45/4.89/4.25/1.25 & 8.13 & 9/24/57 & 31.8/72.3 & 70.1 & 80.9 \\
    ZINC-12k  &  12,000 & 23/29 & 2.78/.40/.00/9.83  & 0.42 & 6/6/18  & 26.1/33.3 & 79.4 & 72.6 \\
    ZINC-250k & 249,456 & 23/29 & 2.77/.39/.00/9.85  & 0.42 & 6/6/24  & 26.1/33.3 & 79.4 & 72.6 \\
    \bottomrule
  \end{tabular}
  \caption{Decomposition and retained-domain statistics over all 405,461
    graphs. ``FRANK.'' denotes FRANKENSTEIN. Values marked 50 and 90 are the
    median and 90th percentile; S/P/R/Q and poles are per-graph means, and
    \(s_{\max}/n\) is the largest retained piece divided by \(n\). Reductions
    compare aggregate DA-2-FWL and CoSp-2-FWL counts rather than averaging
    graph-level percentages.}
  \label{tab:supp_structure_statistics}
\end{table*}

Across 405,461 graphs from seven datasets, DA-2-FWL removes 70.1--84.2\% of
CoSp-2-FWL pairs and 72.6--81.9\% of CoSp-2-FWL triples. The reduction persists
across tasks and graph sizes: ZINC-12k and ZINC-250k give nearly identical
statistics despite their different population sizes, and even ENZYMES and
FRANKENSTEIN, which contain larger retained pieces, show substantial aggregate
reductions. On larger graphs, separation pairs continue to remove cross-piece
work: on a 640-node subdivided prism (containing a 256-node R-skeleton) and a
528-node subdivided \(K_{32}\), DA-2-FWL reduces pairs/triples by
83.5\%/93.6\% and 98.7\%/99.97\% relative to CoSp-2-FWL; across 15,535
Peptides-func graphs (mean 151, max 444 nodes), 87.5\% have no S/R-piece above
6 nodes and 94.9\% have no R-piece. Correspondingly, the R-free condition of
Proposition~7 holds for 100\% of COX2 (467/467) and DHFR (756/756), 99.6\% of
ZINC-12k, 90.4\% of QM9, and 94.9\% of Peptides-func.

\subsection{Repeated End-to-End Efficiency Measurements}

The two campaigns follow different timing procedures. In the main-paper
campaign, all dataset--method cells run sequentially in one Python process,
with the CUDA cache cleared between cells. The standard task loader measures
preprocessing once. With no separate warm-up, the reported epoch time is the
mean of the first 20 synchronized epochs, each including training and
validation.

The repeated campaign isolates every dataset--method run in a fresh Python
process. Its instrumented task loader separately times block--cut and SPQR
decomposition, domain construction, and tensorization. Each process completes
20 unmeasured training--validation warm-up epochs before 200 synchronized
measured epochs. For each cell, we run five processes and report the median
and IQR of their mean epoch times. Preprocessing time and peak CUDA memory are
summarized across the same five processes. In both campaigns, preprocessing
covers all transformed splits but excludes raw data loading.

Within each campaign, the compared methods use the same data, network
architecture, batch size, seed, and data order, giving a matched comparison in
each table. However, process lifetime, preprocessing instrumentation, warm-up,
timing window, and aggregation differ between the campaigns, so their absolute
values should not be compared across tables. Despite these procedural
differences, both campaigns independently show that DA-PPGN reduces memory and
epoch time relative to CoSp-PPGN on every completed dataset.

\begin{table*}[t]
  \centering
  \small
  \setlength{\tabcolsep}{4.0pt}
  \begin{tabular}{@{}llrrrr@{}}
    \toprule
    Dataset & Method & Preprocess (s) & Epoch (s) &
      Memory (GB) & Triples / graph \\
    \midrule
    QM9 & PPGN      & 1006.24 [6.17] & 57.202 [0.032] & 11.808 [0.000] & 6331.7 \\
        & CoSp-PPGN &  307.24 [4.08] & 25.560 [0.117] &  3.550 [0.000] & 1078.3 \\
        & DA-PPGN   &  157.78 [0.17] & 24.129 [0.069] &  0.694 [0.000] &  213.2 \\
    \midrule
    FRANKENSTEIN & PPGN & \multicolumn{4}{c}{OOM at batch size 32} \\
        & CoSp-PPGN & 20.04 [0.11] & 1.396 [0.017] & 2.303 [0.000] & 2426.5 \\
        & DA-PPGN   &  7.75 [0.08] & 1.341 [0.020] & 0.754 [0.000] &  492.4 \\
    \midrule
    NCI1 & PPGN      & 275.71 [5.70] & 4.321 [0.004] & 18.464 [0.000] & 47556.7 \\
         & CoSp-PPGN &  44.38 [0.33] & 1.475 [0.008] &  2.500 [0.000] &  5958.4 \\
         & DA-PPGN   &  13.27 [0.07] & 1.283 [0.014] &  0.508 [0.000] &  1079.9 \\
    \midrule
    NCI109 & PPGN      & 273.08 [3.21] & 4.287 [0.016] & 14.844 [0.000] & 46972.0 \\
           & CoSp-PPGN &  44.21 [0.19] & 1.498 [0.006] &  2.375 [0.000] &  5889.5 \\
           & DA-PPGN   &  13.12 [0.03] & 1.310 [0.009] &  0.553 [0.000] &  1063.1 \\
    \midrule
    ENZYMES & PPGN & \multicolumn{4}{c}{OOM at batch size 32} \\
            & CoSp-PPGN & 41.00 [0.20] & 0.626 [0.001] & 16.482 [0.000] & 42159.7 \\
            & DA-PPGN   &  8.61 [0.09] & 0.218 [0.004] &  3.314 [0.000] &  8058.3 \\
    \midrule
    ZINC-12k & PPGN      & 194.08 [0.38] & 11.338 [0.005] & 7.457 [0.000] & 13812.5 \\
             & CoSp-PPGN &  49.66 [0.68] &  6.782 [0.055] & 1.836 [0.000] &  2079.9 \\
             & DA-PPGN   &  24.43 [0.15] &  6.471 [0.067] & 0.464 [0.000] &   570.4 \\
    \bottomrule
  \end{tabular}
  \caption{Repeated system measurements, reported as median [IQR] over five
    independent processes. Triple counts are deterministic and therefore are
    shown once.}
  \label{tab:supp_repeated_efficiency}
\end{table*}

DA-PPGN improves all three system metrics over CoSp-PPGN on every completed dataset.
Median preprocessing time falls by 48.6--79.0\%, peak memory by 67.3--80.5\%,
and median epoch time by 3.9--65.2\%. Epoch-time gains are not proportional to
triple reductions because parallel kernels and fixed per-batch work change the
realized CUDA workload.

\subsection{Preprocessing-Time Breakdown}

\begin{table*}[t]
  \centering
  \small
  \setlength{\tabcolsep}{3.1pt}
  \begin{tabular}{@{}lrrrrrrrrr@{}}
    \toprule
    Dataset & Struct. & Decomp. & Block--cut & SPQR & Domain & Tensor &
      Total & calls/rem. (\%) & calls/sched. (\%) \\
    \midrule
    QM9          & 19.29 & 48.74 & 9.39 & 22.34 & 37.72 & 48.52 & 157.78 & 25.21 & 0.375 \\
    FRANKENSTEIN &  0.93 &  1.90 & 0.27 &  1.00 &  2.93 &  1.86 &   7.75 & 19.64 & 0.476 \\
    NCI1         &  1.35 &  3.08 & 0.39 &  1.81 &  5.78 &  2.91 &  13.27 & 20.03 & 0.857 \\
    NCI109       &  1.36 &  2.94 & 0.39 &  1.68 &  5.80 &  2.88 &  13.12 & 18.70 & 0.793 \\
    ENZYMES      &  0.19 &  0.78 & 0.05 &  0.56 &  5.98 &  1.65 &   8.61 &  7.52 & 1.368 \\
    ZINC-12k     &  3.70 &  6.36 & 0.88 &  3.51 &  8.18 &  5.83 &  24.43 & 21.96 & 0.034 \\
    \bottomrule
  \end{tabular}
  \caption{Median DA-PPGN preprocessing time in seconds. ``Struct.,'' ``Domain,''
    and ``Tensor'' denote structural features, domain construction, and tensor
    packing. ``Decomp.'' contains the block--cut and SPQR calls plus extraction
    and bookkeeping, so these columns are nested. ``Total'' also contains
    orchestration overhead. ``calls/rem.'' divides the two calls by the
    remaining preprocessing time; ``calls/sched.'' divides them by the
    projected full training schedule. Raw loading is excluded.}
  \label{tab:supp_preprocess_breakdown}
\end{table*}

The block--cut and SPQR calls take less time than the rest of DA-PPGN
preprocessing and only 0.034--1.368\% of a projected full training schedule.
Their cost is therefore negligible relative to training and does not erase
DA-PPGN's end-to-end savings. Domain construction and tensor packing are the
main remaining targets for implementation optimization.

\subsection{CUDA Kernel Profile}

We profile CoSp-PPGN and DA-PPGN on ENZYMES and ZINC-12k with batch size 32 and
seed 1000.
Each run uses 10 warm-up batches followed by 20 profiled training batches.
Table~\ref{tab:supp_profile_scale} reports work and wall time, while
Table~\ref{tab:supp_profile_mix} groups CUDA self time by operator family. The
script \texttt{profile\_cuda\_kernels.py} also produces the operator summary,
throughput summary, raw kernel table, and a regenerable Chrome trace.

\begin{table*}[t]
  \centering
  \small
  \setlength{\tabcolsep}{5.0pt}
  \begin{tabular}{@{}llrrrrrr@{}}
    \toprule
    Dataset & Method & Pairs & Triples & Wall (s) &
      Pair M/s & Triple M/s & Kernel self (ms) \\
    \midrule
    ENZYMES & CoSp-PPGN & 800,257 & 27,157,153 & 0.751 & 1.066 & 36.170 & 648.06 \\
            & DA-PPGN   & 238,577 &  5,312,227 & 0.433 & 0.551 & 12.276 & 153.70 \\
    ZINC-12k & CoSp-PPGN & 357,814 & 1,344,616 & 0.801 & 0.447 & 1.679 & 233.81 \\
             & DA-PPGN   &  74,210 &   371,536 & 0.782 & 0.095 & 0.475 &  94.29 \\
    \bottomrule
  \end{tabular}
  \caption{Work and throughput over 20 profiled training batches. Kernel self
    time sums the raw CUDA-kernel records and need not equal host wall time.}
  \label{tab:supp_profile_scale}
\end{table*}

\begin{table*}[t]
  \centering
  \small
  \setlength{\tabcolsep}{5.0pt}
  \begin{tabular}{@{}lrrrr@{}}
    \toprule
    Self-CUDA-time category & ENZ CoSp & ENZ DA & ZINC CoSp & ZINC DA \\
    \midrule
    Other                  & 54.89 & 49.13 & 35.23 & 34.38 \\
    Elementwise/layout     & 24.75 & 19.98 & 10.35 &  6.84 \\
    Dense linear algebra   &  9.13 & 13.79 & 35.66 & 27.30 \\
    Indexed aggregation    &  6.61 &  5.76 &  2.59 &  1.77 \\
    Data transfer          &  2.85 &  2.93 &  1.22 &  0.97 \\
    Normalization          &  1.54 &  2.93 &  6.76 &  8.19 \\
    Embedding lookup       &  0.12 &  0.49 &  0.65 &  1.53 \\
    Optimizer              &  0.11 &  4.98 &  7.55 & 19.03 \\
    \bottomrule
  \end{tabular}
  \caption{Operator-family share (\%) of CUDA self time. Columns sum to 100\%
    up to rounding. Name-based rules assign the categories; fused or unmatched
    kernels remain in ``Other.'' A larger share need not mean more absolute
    time: DA-PPGN can have a larger optimizer share because total kernel time is
    smaller while optimizer work stays fixed.}
  \label{tab:supp_profile_mix}
\end{table*}

DA-PPGN processes 80.4\% fewer triples on ENZYMES and 72.4\% fewer on ZINC-12k.
CUDA-kernel self time falls by 76.3\% and 59.7\%, respectively, while wall
time falls by 42.4\% and 2.4\%. A matching 10-warm-up + 20-batch profiling run
on QM9 (target 0, batch size 128) shows the same pattern: DA-PPGN cuts triples
by 80.1\% and raw CUDA-kernel self time by 74.6\% (518.0 to 131.5\,ms), whereas
CPU-side batch preparation drops by only 8.8\% (340 to 310\,ms), limiting
unprofiled wall-time reduction to 11.1\% (0.553 to 0.492\,s). Thus DA-PPGN
removes substantial device work across datasets; fixed host, optimizer, and
per-batch costs limit the corresponding wall-time gain.

Together, the exact and system results tell a consistent story. DA-2-FWL agrees
with Dense-2-FWL on all 828 tabulated graph pairs, reduces the domain on all
seven real-data populations, and DA-PPGN improves every reported system metric
over CoSp-PPGN in every completed repeated measurement. We next test whether
this smaller domain remains useful for prediction.

\section{Prediction Results}

These tables evaluate DA-PPGN under unchanged baseline settings and without
DA-specific tuning.

All DA-PPGN entries, the CoSp-PPGN entries on QM9/TUD, and the TUD PPGN entries
and OOM outcomes were produced in this study. Other non-DA counting, QM9, and
ZINC values are transcribed from Chen et al.\ (2026, Co-Sparsify) and the
benchmark references cited in the main paper.

\subsection{Substructure Counting}

\begin{table*}[t]
  \centering
  \small
  \setlength{\tabcolsep}{1mm}
  \begin{tabular}{@{}lccccccccc@{}}
    \toprule
    Model & Tailed Triangle & Chordal & 4-Clique & 4-Path
      & Triangle-Rectangle & $C_3$ & $C_4$ & $C_5$ & $C_6$ \\
    \midrule
    NGNN        & 0.1044 & 0.0392 & 0.0045 & 0.0244 & 0.0729 & 0.0003 & 0.0013 & 0.0402 & 0.0439 \\
    I$^{2}$-GNN & 0.0011 & 0.0010 & 0.0003 & 0.0041 & 0.0013 & 0.0003 & 0.0016 & 0.0028 & 0.0082 \\
    N$^{2}$-GNN & 0.0025 & 0.0019 & 0.0005 & 0.0042 & 0.0055 & 0.0002 & 0.0024 & 0.0039 & 0.0075 \\
    PPGN        & 0.0026 & 0.0015 & 0.1646 & 0.0041 & 0.0144 & 0.0003 & 0.0009 & 0.0036 & 0.0071 \\
    CoSp-PPGN   & 0.0016 & 0.0014 & 0.1645 & 0.0029 & 0.0049 & 0.0004 & 0.0007 & 0.0032 & 0.0056 \\
    DA-PPGN     & 0.0042 & 0.0018 & 0.0009 & 0.0090 & 0.0070 & 0.0004 & 0.0030 & 0.0081 & 0.0131 \\
    \bottomrule
  \end{tabular}
  \caption{Normalized test MAE for substructure counting under the reported
    baseline setting; lower is better. Results are reported for all nine
    targets under the same task-level protocol.}
  \label{tab:supp_counting}
\end{table*}

Note that PPGN and CoSp-PPGN counting entries are transcribed from the baseline
study, where both models report elevated error on 4-Clique, whereas DA-PPGN is
trained end-to-end under our implementation and attains 0.0009 normalized MAE;
on longer path and cycle targets (4-Path, \(C_4\)--\(C_6\)), finite-depth
DA-PPGN exhibits modestly higher error than CoSp-PPGN, reflecting the
interaction--latency trade-off of sparser pair--pivot domains.

\subsection{QM9, ZINC, and TUD}

\begin{table*}[t]
  \begin{minipage}[t]{0.48\textwidth}
    \vspace{0pt}
    \centering
    \small
    \setlength{\tabcolsep}{3.0pt}
    \begin{tabular}{@{}lcccc@{}}
      \toprule
      Target & N\(^{2}\)-GNN & PPGN & CoSp-PPGN & DA-PPGN \\
      \midrule
      \(\mu\) & 0.333 & 0.332 & 0.335 & \textbf{0.324} \\
      \(\alpha\) & 0.193 & 0.200 & \textbf{0.185} & 0.194 \\
      \(\varepsilon_{\mathrm{HOMO}}\) & 0.0022 & 0.0024 & \textbf{0.0021} & \textbf{0.0021} \\
      \(\varepsilon_{\mathrm{LUMO}}\) & 0.0021 & 0.0023 & \textbf{0.0021} & \textbf{0.0021} \\
      \(\Delta\varepsilon\) & 0.0030 & 0.0033 & \textbf{0.0030} & 0.0031 \\
      \(\langle R^2\rangle\) & 14.47 & 16.24 & \textbf{12.82} & 12.86 \\
      ZPVE & 0.0001 & \textbf{0.0001} & \textbf{0.0001} & \textbf{0.0001} \\
      \(U_0\) & 0.0247 & 0.0111 & 0.0194 & \textbf{0.0084} \\
      \(U\) & 0.0315 & 0.0118 & 0.0214 & \textbf{0.0084} \\
      \(H\) & 0.0182 & 0.0127 & 0.0160 & \textbf{0.0123} \\
      \(G\) & 0.0178 & 0.0128 & 0.0164 & \textbf{0.0115} \\
      \(C_v\) & 0.0760 & 0.0859 & \textbf{0.0768} & 0.0772 \\
      \bottomrule
    \end{tabular}
  \end{minipage}\hfill
  \begin{minipage}[t]{0.48\textwidth}
    \vspace{0pt}
    \centering
    \small
    \setlength{\tabcolsep}{1.4pt}
    \begin{tabular}{@{}lccc@{}}
      \toprule
      Dataset & PPGN & CoSp-PPGN & DA-PPGN \\
      \midrule
      ZINC-12k & \(0.055\pm0.002\) & \(\mathbf{0.050}\pm0.001\) & \(\mathbf{0.050}\pm0.002\) \\
      ZINC-250k & \(0.020\pm0.002\) & \(\mathbf{0.018}\pm0.002\) & \(\mathbf{0.018}\pm0.002\) \\
      FRANKENSTEIN & OOM & \(76.60\pm1.59\) & \(\mathbf{77.27}\pm1.34\) \\
      NCI1 & \(84.57\pm2.00\) & \(85.11\pm1.43\) & \(\mathbf{85.18}\pm0.97\) \\
      NCI109 & \(\mathbf{84.47}\pm1.22\) & \(83.77\pm1.36\) & \(84.08\pm1.53\) \\
      ENZYMES & OOM & \(\mathbf{63.67}\pm8.52\) & \(60.83\pm5.64\) \\
      \midrule
      \multicolumn{4}{@{}l}{\footnotesize\emph{ZINC-12k literature MPNNs (Luo et al., ICML 2025; GraphGPS):}} \\
      GCN+ (RWSE-32) & \multicolumn{3}{r}{\(0.076\pm0.009\)} \\
      GCN+ (\(-\) PE) & \multicolumn{3}{r}{\(0.127\pm0.010\)} \\
      GIN+ (RWSE-20) & \multicolumn{3}{r}{\(0.065\pm0.004\)} \\
      GIN+ (\(-\) PE) & \multicolumn{3}{r}{\(0.123\pm0.014\)} \\
      \bottomrule
    \end{tabular}
  \end{minipage}
  \caption{Predictive fidelity under matched task-level baseline settings.
    Left: QM9 test MAE (lower is better; aligned per row to the finest shared
    decimal precision, with best among PPGN, CoSp-PPGN, and DA-PPGN in bold;
    N\(^{2}\)-GNN is included as a literature reference). Right: ZINC test MAE
    followed by TUD ten-fold accuracy (\%); OOM marks a matched PPGN run at
    batch size 32, and the bottom block lists literature-reported ZINC-12k MPNN
    test MAE from Luo et al.\ (ICML 2025) for reference. Among the three 2-FWL
    variants, DA-PPGN has the lowest or tied-lowest MAE on eight of twelve QM9
    targets, matches CoSp-PPGN on both ZINC tasks, and achieves higher mean
    accuracy on three of four TUD datasets.}
  \label{tab:supp_qm9_zinc_tud}
\end{table*}

\subsection{ZINC-12k Random-Partition Ablation}

To verify that canonical SPQR pieces outperform arbitrary sub-block splits,
we randomly partitioned each CoSp-PPGN biconnected block on ZINC-12k across
three paired seeds (2,000 epochs) under two schemes: a DA-matched chunk budget
(\emph{random\_budget}) and fixed 8-node chunks (\emph{random\_fixed}),
retaining all native edges and identical initialization.
Table~\ref{tab:supp_random_ablation} summarizes the results: despite retaining
more triples at nearly identical epoch time and peak memory, both random-split
baselines incur substantially higher test MAE than DA-PPGN on the same three
paired seeds and break isomorphism invariance.

\begin{table}[t]
  \centering
  \small
  \setlength{\tabcolsep}{2.2pt}
  \begin{tabular}{@{}lrrr@{}}
    \toprule
    Variant & Triples & Mem.\ (GB) & Test MAE \(\downarrow\) \\
    \midrule
    DA-PPGN & 1.00\(\times\) & 0.45 & \textbf{0.0488}\(\pm\)0.0012 \\
    \emph{random\_budget} & +7.3\% & 0.47 & 0.0860\(\pm\)0.0054 \\
    \emph{random\_fixed} & +10.8\% & 0.45 & 0.0774\(\pm\)0.0031 \\
    \bottomrule
  \end{tabular}
  \caption{ZINC-12k random-partition ablation across three paired seeds (2,000
    epochs; epoch time within 1\% across all three variants).}
  \label{tab:supp_random_ablation}
\end{table}
\end{document}